\documentclass[10pt,journal,compsoc]{IEEEtran}
\usepackage{xcolor}
\usepackage{amsfonts, amsmath, amssymb, amsthm}
\newtheorem{theorem}{Theorem}
\newtheorem{lemma}{Lemma}

\theoremstyle{definition}
\newtheorem{definition}{Definition}
\newtheorem{remark}{Remark}

\newtheorem{assumption}{Assumption}

\usepackage{graphicx}
\usepackage{subfigure}
\usepackage{float}
\usepackage{tabularx}
\usepackage{booktabs}
\usepackage{multicol}
\usepackage{multirow}
\usepackage{bbm}
\newcommand{\f}[1]{\boldsymbol{#1}}

\PassOptionsToPackage{hyphens}{url}\usepackage[colorlinks]{hyperref}
\hypersetup{colorlinks,breaklinks,linkcolor=red,urlcolor=blue,anchorcolor=blue,citecolor=blue}
\usepackage{cleveref}
\usepackage{algorithm}
\usepackage{algorithmic}
\ifCLASSOPTIONcompsoc
  \usepackage[nocompress]{cite}
\else
  \usepackage{cite}
\fi

\ifCLASSINFOpdf
\else
\fi

\begin{document}
%

\title{
Robust Tensor Autoregression with Heavy-Tailed Losses
}
%
%
%
%

\author{
Xinyu~Chen, Christian~Kümmerle, and~Jinhua Zhao

\IEEEcompsocitemizethanks{\IEEEcompsocthanksitem Xinyu Chen is with the Institute of Artificial Intelligence and the Department of Civil, Environmental and Construction Engineering, University of Central Florida, Orlando, FL 32816, USA (e-mail: chenxy346@gmail.com).
\IEEEcompsocthanksitem Christian Kümmerle is with the School of Data, Mathematical, and Statistical Sciences and the Institute of Artificial Intelligence, University of Central Florida, Orlando, FL 32816, USA (e-mail: kuemmerle@ucf.edu).
\IEEEcompsocthanksitem Jinhua Zhao is with the Department of Urban Studies and Planning, Massachusetts Institute of Technology, Cambridge, MA 02139, USA (e-mail: jinhua@mit.edu). \\

}
\thanks{(Corresponding author: Xinyu Chen)}}

\IEEEtitleabstractindextext{%
\begin{abstract}

High-dimensional time series models such as vector autoregression (VAR) suffer from over-parameterization and from sensitivity to heavy-tailed noise and outliers. We propose a robust tensor autoregression (TAR) framework that combines a low-rank Tucker decomposition model of the coefficient tensor with a family of smoothed robust losses governed by a shape parameter $p\in[0,1]$ and a threshold $\delta>0$. The family has a quadratic core and interpolates between the convex Huber loss ($p=1$) and the nonconvex log-Huber loss ($p=0$), with $\ell_p$-type tails for $0<p<1$; we bound its gradients and identify the residual densities it implies. The resulting nonconvex problem is solved by alternating minimization with iteratively reweighted least squares (IRLS) block updates, each reduced to a linear system that is solved by warm-started conjugate gradient (CG) and evaluated by an Einstein-summation scheme that avoids forming Kronecker products. Under bounded-iterate and uniform-curvature assumptions, we show that every block update decreases the objective, that the squared gradient norm is summable along the iterates, and that every limit point is a stationary point. On Wikipedia page views with additive Student-$t$ noise, the Huber loss significantly reduces the error under Cauchy noise but the error reduction becomes marginal for a relatively large degree of freedom. On high-dimensional hourly Wikipedia page views and daily North American temperatures, the TAR model achieves the best prediction performance with robust losses and outperforms the baseline models.

\end{abstract}

}

\maketitle

\IEEEdisplaynontitleabstractindextext

%
\IEEEpeerreviewmaketitle

\section{Introduction}
\IEEEPARstart{T}{ensor} decomposition has emerged as a powerful paradigm for modeling multi-dimensional data in real-world systems, leveraging low-rank representations to capture underlying latent structures \cite{kolda2009tensor, sidiropoulos2017tensor}, exploit sparsity \cite{sun2017provable, cheng2022rethinking}, and mitigate over-parameterization \cite{wang2022high, wang2024high, harris2021time, chen2024discovering, liu2021tensor}. When applied to real-world high-dimensional time series data, classical vector autoregression (VAR) models often show overly large coefficient matrices, which are in the form of a tensor. In literature, tensor decomposition arises as an efficient compression method for mitigating the over-parameterization in autoregressive processes \cite{wang2022high, wang2024high, harris2021time, chen2024discovering}. Furthermore, the standard Gaussian residual assumption makes these models highly vulnerable to heavy-tailed noise, anomalous bursts, and extreme outliers, resulting in unstable estimates and poor predictive performance.

To address the challenges of high dimensionality and sensitivity to noise, this paper establishes a robust tensor autoregression (TAR) framework. Specifically, we investigate two fundamental pathways including model formulation and algorithmic optimization to achieve a scalable and robust model. First, how to seamlessly integrate nonconvex heavy-tailed loss functions into low-rank tensor decomposition frameworks? Second, how to efficiently solve the nonconvex optimization problem arising from joint estimation of nonconvex losses and multi-linear decision variables at scale? We answer both questions throughout this work and make the following contributions:
\begin{itemize}
\item We propose a robust tensor autoregression model with a unified robust loss function, which handles heavy-tailed noises in real-world time series. The nonconvex smoothed robust loss function continuously interpolates between the Huber loss and the log-Huber loss, governed by a shape parameter $p\in[0,1]$ and a threshold $\delta$. At $p=1$, it reduces to the Huber loss with linear tails, at $p=0$, it reduces to the log-Huber loss with logarithmic tails, and for intermediate $p$ it passes through an $\ell_p$-quasi-norm tail regime. This work shows that the gradient of this robust loss is bounded between the Huber and log-Huber gradients, and derives the associated Gibbs-density residual distributions that this family of losses implicitly assumes.
\item Because the objective of robust tensor autoregression is nonconvex both in the loss function and in the Tucker tensor decomposition of the autoregressive coefficients, we develop an alternating minimization scheme where each block subproblem is solved via iteratively reweighted least squares (IRLS). Since the subproblems are shown to reduce to generalized Sylvester equations, we solve them by proposing a conjugate gradient (CG)-based IRLS optimization algorithm. To keep this tractable at scale, we design an Einstein summation based computational scheme that avoids an explicit construction of large Kronecker products when computing the multi-linear combinations in these subproblems.
\item We conduct extensive prediction experiments on the hourly Wikipedia page view time series data and the daily station-level North America temperature time series data at both univariate and high-dimensional scales. Using the controlled experiments with synthetic Student-$t$ noise at varying degrees of freedom, we demonstrate that the robust autoregression with Huber and robust losses outperforms the $\ell_2$-norm autoregression, particularly in the case of Cauchy noises. Evaluating the robust tensor autoregression on Wikipedia and climate data verifies the significance of robust losses, and the model benefits from the validated shape parameter of robust losses in the presence of heavy-tailed noises.
\end{itemize}

The remainder of this paper is organized as follows. Section~\ref{literature} reviews the related literature, and Section~\ref{preliminaries} introduces the preliminary theoretical background of tensor autoregression models. Sections~\ref{loss_section} and \ref{method_section} elaborate on the heavy-tailed loss functions and their adoption in the robust tensor autoregression model, respectively. Section~\ref{experiments} reports empirical results on real-world time series data. Finally, we conclude the study in Section~\ref{conclusion}.

\section{Literature Review}\label{literature}

In this section, we first review the literature from the fields of robust statistics and optimization, aligning this study with the existing work. Then, we connect the existing methods such as time series autoregression and tensor decomposition with the tensor autoregression framework.

\subsection{Robust Statistics}\label{sec:robust_statistics}

Robust statistics seeks estimators that remain stable under departures from idealized distributional assumptions, including gross-error contamination and heavy-tailed noise \cite{huber2009robust}. The $p=1$ endpoint of our robust loss family \eqref{smoothed_lp_log_loss} coincides with the convex loss with quadratic center and linear tail proposed by Huber in \cite{huber1964robust} used in the M-estimation for contaminated normal location models. Hampel's influence-function analysis formalized local sensitivity to contamination, providing a complementary framework for assessing robustness \cite{hampel1974influence}. Beyond bounded scores, nonconvex redescending losses make the score contribution of extreme residuals tend to zero \cite{huber2009robust}. A likelihood-based route to such behavior is Student-$t$ modeling: Lange et al.\ \cite{lange1989robust} developed robust estimation under $t$-distributed errors, whose negative log-likelihood has logarithmic tail growth and a redescending location score. More recently, adaptive Huber regression has linked threshold selection to sample size, dimension, and error moments to balance estimation bias and robustness under heavy tails \cite{sun2020adaptive}, while Barron \cite{barron2019ageneral} introduced a smooth parametric family unifying several convex and nonconvex robust losses, together with a probabilistic interpretation for its normalizable members. Our loss family follows this M-estimation perspective, retaining an exactly quadratic core while interpolating between linear, sublinear, and logarithmic tails through explicit threshold and shape parameters.

\subsection{Optimization over Robust Losses}


To capture conditional distribution heterogeneities, quantile regression \cite{wang2012quantile} has been extended to time series via Quantile Autoregression (QAR) \cite{koenker2006quantile} and ultra-high-dimensional quantile tensor regression \cite{lu2020high}. However, optimizing non-smooth quantile objectives over multi-linear tensor parameter spaces necessitates specialized linear programming, interior-point methods, or smoothed surrogates, which incur prohibitive computational costs at scale \cite{koenker2006quantile, wang2012quantile}.
Beyond convex formulations such as the Huber loss \cite{huber1964robust}, adaptive Huber regression \cite{sun2020adaptive}, and quantile loss \cite{wang2012quantile}, nonconvex redescending losses, including Tukey's biweight, Cauchy, Welsch, pseudo-Huber, and Barron's parameterized robust loss family \cite{barron2019ageneral}, offer significantly stronger resistance to severe outliers. The decaying score functions (i.e., influence functions) of these nonconvex losses ensure that the gradient contributions of extreme residual deviations vanish toward zero \cite{barron2019ageneral}. Nevertheless, optimizing nonconvex objectives over multi-way tensor structures presents severe computational challenges due to local minima and non-differentiability. To solve these nonconvex problems, algorithmic paradigms including Iteratively Reweighted Least Squares (IRLS) \cite{Lerman-J-IMA2018, kummerle2021iteratively, kummerle2018harmonic}, Majorization-Minimization (MM) frameworks \cite{lange2016mm}, and Graduated Non-Convexity (GNC) continuation techniques \cite{yang2020graduated} locally approximate nonconvex losses via weighted quadratic surrogates. Although IRLS and relaxation strategies have proven effective in low-rank matrix recovery \cite{kummerle2018harmonic} and subspace learning \cite{Lerman-J-IMA2018}, scalable algorithms for optimizing nonconvex smoothed robust loss families over tensor autoregression frameworks remain under-explored.

\subsection{Time Series Autoregression} \label{sec:time_series_autoregression}

Vector autoregression (VAR) serves as a baseline framework for modeling linear temporal dependencies and dynamic cross-correlations in multivariate time series data \cite{lutkepohl2005new}. However, for high-dimensional time series with dimension $N$ and large order $d$, standard VAR with $dN^2$ autoregressive parameters suffers from severe over-parameterization, sample inefficiency, and computational instability, commonly known as the curse of dimensionality \cite{kutz2016dynamic, chen2021bayesian, wang2022high, harris2021time, wang2025latent}. To mitigate this issue, extensive literature has focused on imposing structural regularizations on the parameter matrix. One stream of literature employs sparse regularizations, such as LASSO \cite{tibshirani1996regression} and Group LASSO \cite{basu2015regularized, basu2019low}, to enforce entrywise or group-wise sparsity. Another line of work leverages low-rankness through Reduced-Rank VAR (RR-VAR) \cite{izenman1975reduced, reinsel1998multivariate}, which projects high-dimensional transitions onto lower-dimensional subspaces via the use of matrix factorization. Although effective in parameter reduction, these matrix-centric formulations flatten multi-way parameters, failing to capture the distinct yet coupled low-rank structures simultaneously present across predictor, response, and temporal lag dimensions.

To fully exploit such multi-dimensional subspace interactions, recent advances have extended VAR into higher-order tensor structures \cite{wang2022high, wang2024high, harris2021time, chen2024discovering}. Tensor Autoregressive (TAR) models apply CP or Tucker decompositions to coefficient tensors \cite{harris2021time, wang2022high}. By decomposing the transition tensor into low-rank factor matrices and a small core tensor, TAR achieves substantial parameter compression, while offering physical interpretability of spatiotemporal interactions \cite{harris2021time, chen2024discovering}. Despite the representative progress in TAR, existing formulations predominantly rely on standard Gaussian noise assumptions optimized via least squares \cite{wang2022high, wang2024high, harris2021time, chen2024discovering}. In real-world complex systems, observed time series are frequently corrupted by heavy-tailed distributions, abrupt sensor glitches, or extreme outliers \cite{huber1964robust, huber2009robust}. Under non-Gaussian or contaminated environments, standard TAR models suffer from severe parameter degradation due to the unbounded sensitivity of $\ell_2$-norm losses. This crucial gap highlights the pressing need for a unified framework that simultaneously handles high-dimensional interactions and robust estimation against non-Gaussian noise.


\subsection{Tensor Decomposition}

Tensor decomposition provides a framework for reduced-rank representation and dimensionality reduction of multi-dimensional data and variables \cite{kolda2009tensor, sidiropoulos2017tensor}. Among various tensor canonical formulas, the CP decomposition expresses a tensor as a sum of rank-one tensors, whereas the Tucker decomposition decomposes a tensor into a core tensor interacting with factor matrices along each mode \cite{kolda2009tensor, sidiropoulos2017tensor}. When the core tensor is an identity tensor, Tucker decomposition reduces to CP decomposition. In time series modeling, tensor structured priors have been increasingly integrated into VAR models to mitigate the over-parameterization \cite{harris2021time, wang2022high, wang2024high, wang2025latent, chen2024discovering, chen2025dynamic}. For instance, Wang et al. \cite{wang2022high} established high-dimensional VAR with tensor decomposition, and Chen et al. \cite{chen2024discovering} developed time-varying tensor autoregression for modeling spatiotemporal dynamic systems. However, the majority of existing tensor decomposition algorithms and TAR frameworks rely fundamentally on Gaussian noise assumptions. Although robust tensor completion and robust tensor PCA have been explored via $\ell_1$-norm for tensor recovery \cite{goldfarb2014robust, lu2019tensor}, seamlessly integrating a unified family of nonconvex smoothed heavy-tailed loss functions into dynamic multi-linear Tucker autoregression remains an unaddressed challenge.

\section{Preliminaries}\label{preliminaries}

In this section, we first provide the basic notations. Then, we give the background and mathematical optimization of tensor autoregression with Tucker decomposition, where the operations of tensor computations are also elaborated.

\subsection{Notation}

In Table~\ref{notation}, we summarize the basic symbols and notation used throughout the paper. Notably, $\mathbb{R}$ and $\mathbb{R}^{+}$ denote the set of real numbers and the set of positive real numbers, respectively. The notation $\mathbb{Z}^{+}$ represents the set of positive integers. $\|\cdot\|_2$ for a vector is the $\ell_2$-norm, but it becomes the spectral norm of a matrix, i.e., the largest singular value of the given matrix.

\begin{table}[h!]
\centering
\caption{Summary of basic notation.}
\label{notation}
\begin{tabular}{l|l} 
\toprule
Notation & Description \\ 
\midrule
$x \in \mathbb{R}$ & Scalar \\
$\boldsymbol{x} \in \mathbb{R}^{n}$ & Vector of length $n$ \\
$\boldsymbol{X} \in \mathbb{R}^{m \times n}$ & Matrix of size $m \times n$ \\
$\mathcal{X}\in\mathbb{R}^{m\times n\times k}$ & Tensor of size $m\times n\times k$ \\
$[i]$ & Integer set $\{1, 2, \ldots, i\}$, $i \in \mathbb{Z}^{+}$ \\
$[i, j]$ & Integer set $\{i, i+1, \ldots, j\}$, $i < j$ \\
$[\cdot]_{i,j}$ & $(i,j)$-th entry of a matrix \\
$\|\cdot\|_1$ & $\ell_1$-norm (i.e., sum of absolute values) \\
$\|\cdot\|_2$ & $\ell_2$-norm (i.e., Euclidean norm) \\
$\|\cdot\|_F$ & Frobenius norm \\
$\operatorname{diag}(\cdot)$ & Diagonalization operator \\
$\operatorname{vec}(\cdot)$ & Vectorization operator \\
$\operatorname{tr}(\cdot)$ & Matrix trace operator \\
$\cdot^\dagger$ & Moore–Penrose inverse of matrix \\
$\langle\cdot,\cdot\rangle_{\boldsymbol{A}}$ & Inner product with matrix $\boldsymbol{A}$ \\
\bottomrule
\end{tabular}
\end{table}

\subsection{Tensor Autoregression} \label{sec:tensor_autoregression}

In what follows, we introduce the mathematical formulations of the tensor autoregression which stems from the classical VAR for modeling multi-linear dependencies with tensor decomposition in high-dimensional time series \cite{harris2021time, wang2022high, wang2024high, chen2024discovering, chen2025dynamic, tim2026low}. Let $\{\boldsymbol{y}_t\}_{t=1}^{T}$, with
$\boldsymbol{y}_t\in\mathbb{R}^{N}$, denote an observed
multivariate time series, where $N$ is the number of variables
and $T$ is the number of observed time points.
Let $d\in\{1,\ldots,T-1\}$ denote the autoregressive order,
i.e., the number of lags included in the model. The VAR($d$) model is then defined as in \Cref{var_def}.

\begin{definition}[Vector autoregression \cite{lutkepohl2005new}]\label{var_def}
For any time series $\boldsymbol{y}_t\in\mathbb{R}^{N}$ at time step $t\in[T]$, an order-$d$ VAR, denoted by VAR($d$), specifies the data-generating process such that
\begin{equation}\label{var_vector_form}
\boldsymbol{y}_{t}=\boldsymbol{\mu}+\sum_{k=1}^{d}\boldsymbol{A}_k\boldsymbol{y}_{t-k}+\boldsymbol{\varepsilon}_{t},
\end{equation}
where $\boldsymbol{\mu}\in\mathbb{R}^{N}$ is the intercept vector and $\boldsymbol{A}_k\in\mathbb{R}^{N\times N}, k\in[d]$ are coefficient matrices of VAR($d$), and $\boldsymbol{\varepsilon}_t$ are independent, centered residual or innovation vectors with $\mathbb{E}[\boldsymbol{\varepsilon}_t \boldsymbol{\varepsilon}_t^{\top}] = \boldsymbol{\Sigma}$ for some covariance matrix $\boldsymbol{\Sigma}\in\mathbb{R}^{N\times N}$.
\end{definition}
The coefficient matrices $\{\f{A}_k\}_{k\in[d]}$ represent the auto-correlations between $\boldsymbol{y}_t$ and $\boldsymbol{y}_{t-k}$ over all time steps $t\in[T]$. Specific distributional assumptions on the innovations $\f{\varepsilon}_t$, such as Gaussianity \cite[Sec.~3.4.1]{lutkepohl2005new}, are common.

In fact, it is possible to stack the coefficient matrices of VAR($d$) into a tensor
$\mathcal{A}\triangleq\{\boldsymbol{A}_k\}_{k\in[d]}\in\mathbb{R}^{N\times N\times d}$. A limitation of the VAR($d$) model is that in the case of multivariate time series whose dimension $N$ is large with $N\gg T$, the number of coefficients $dN^2$ in $\mathcal{A}$ vastly exceeds $NT$ observations, leading to a significant instability and over-parametrization of the VAR($d$) model in this case.

The over-parameterization issue can be mitigated by reduced-rank vector autoregression (RR-VAR) models, which impose a low-rank matrix factorization on the concatenated VAR($d$) coefficient matrix \cite{izenman1975reduced, reinsel1998multivariate}. A rank-$r$ factorization uses $Nr+Ndr$ factor parameters in place of $dN^2$ coefficients. However, it does not impose separate low-rank constraints on the predictor and lag modes, potentially leaving a large estimation burden when data are limited \cite{wang2022high}.

To exploit shared structure across response variables, predictor variables, and lags, we impose a Tucker decomposition on the coefficient tensor $\mathcal{A}$:
\begin{equation}\label{tucker_decomposition}
{\mathcal{A}}={\mathcal{G}}\times_1\boldsymbol{W}\times_2\boldsymbol{U}\times_3\boldsymbol{V},
\end{equation}
where $\times_{j},\forall j\in\{1,2,3\}$ denotes the mode-$j$ product between tensor and matrix, see Definition~\ref{modal_prod_def}. If this Tucker decomposition takes the multi-linear rank $(R_w,R_u,R_v)$, then ${\mathcal{G}}\in\mathbb{R}^{R_w\times R_u\times R_v}$ is the core tensor, representing the interactions among multiple dimensions, while $\boldsymbol{W}\in\mathbb{R}^{N\times R_w}$, $\boldsymbol{U}\in\mathbb{R}^{N\times R_u}$, and $\boldsymbol{V}\in\mathbb{R}^{d\times R_v}$ are factor matrices \cite{kolda2009tensor}, corresponding to three dimensions of the coefficient tensor ${\mathcal{A}}$. The resulting parameterization uses $NR_w+NR_u+dR_v+R_wR_uR_v$ factor and core parameters in place of $dN^2$ coefficients.

\begin{definition}[Modal product \cite{golub2013matrix}]\label{modal_prod_def}
For any tensor $\mathcal{G}\in\mathbb{R}^{r_1\times r_2\times \cdots\times r_d}$ and matrix $\boldsymbol{U}\in\mathbb{R}^{n\times r_k}$, each entry of the modal product $\mathcal{G}\times_k\boldsymbol{U}$ is defined as follows,
\begin{equation}
\begin{aligned}
&[\mathcal{G}\times_k\boldsymbol{U}]_{j_1,\cdots,j_{k-1},i,j_{k+1},\cdots,j_d} \\
=&\sum_{j_k=1}^{r_k}[\mathcal{G}]_{j_1,\cdots,j_{k-1},j_k,j_{k+1},\cdots,j_d}\cdot[\boldsymbol{U}]_{i,j_k},
\end{aligned}
\end{equation}
where $i\in[n]$ and $j_k\in[r_k]$ for $k\in[d]$. The resulting tensor $\mathcal{G}\times_k\boldsymbol{U}$ is of size $r_1\times\cdots r_{k-1}\times n\times r_{k+1}\times\cdots\times r_d$.
\end{definition}

According to the principle of tensor unfolding \cite{kolda2009tensor}, the mode-1 unfolding ${\mathcal{A}}_{(1)}$ is a matrix of size $N\times (dN)$, and the Tucker decomposition in Eq.~\eqref{tucker_decomposition} can be written in the form of matrices such that
\begin{equation}\label{mode1_tensor_factorization}
{\mathcal{A}}_{(1)}\triangleq[\boldsymbol{A}_1\quad\boldsymbol{A}_2\quad\cdots\quad\boldsymbol{A}_{d}]=\boldsymbol{W}\boldsymbol{G}(\boldsymbol{V}\otimes\boldsymbol{U})^\top.
\end{equation}
Using the $n$-th row of $\boldsymbol{A}_{k}$, denoted by $\boldsymbol{a}_{n,k}\in\mathbb{R}^{N}$, we have $[\boldsymbol{a}_{n,1}^\top\quad\boldsymbol{a}_{n,2}^\top\quad\cdots\quad\boldsymbol{a}_{n,d}^\top]=\boldsymbol{w}_{n}^\top\boldsymbol{G}(\boldsymbol{V}\otimes\boldsymbol{U})^\top$, 
which is the Tucker decomposition of the $n$-th row of $\mathcal{A}_{(1)}$. Here, $\otimes$ denotes the Kronecker product between two matrices, see Definition~\ref{kron_def}. Analogously, $\boldsymbol{G}\triangleq\mathcal{G}_{(1)}\in\mathbb{R}^{R_w\times(R_uR_v)}$ is the mode-1 unfolding of the core tensor $\mathcal{G}$. The $n$-th row of $\boldsymbol{W}\in\mathbb{R}^{N\times R_w}$ is denoted by $\boldsymbol{w}_n\in\mathbb{R}^{R_w}$ for any $n\in[N]$.

\begin{definition}[Kronecker product \cite{golub2013matrix}]\label{kron_def}
For any matrices $\boldsymbol{X}\in\mathbb{R}^{m\times n}$ and $\boldsymbol{Y}\in\mathbb{R}^{h\times k}$, the Kronecker product $\boldsymbol{X}\otimes\boldsymbol{Y}$ is defined as follows,
\begin{equation}
\boldsymbol{X}\otimes\boldsymbol{Y}=\begin{bmatrix}
x_{11}\boldsymbol{Y} & \cdots & x_{1n}\boldsymbol{Y} \\
\vdots & \ddots & \vdots \\
x_{m1}\boldsymbol{Y} & \cdots & x_{mn}\boldsymbol{Y} \\
\end{bmatrix}\in\mathbb{R}^{(mh)\times (nk)},
\end{equation}
where each block is a matrix $x_{ij}\boldsymbol{Y}\in\mathbb{R}^{h\times k}$, in which the matrix $\boldsymbol{Y}$ is multiplied by $x_{ij}$ for any $i\in[m]$ and $j\in[n]$, i.e., $(i,j)$-th entry of the matrix $\boldsymbol{X}$.
\end{definition}




Thus, if we assume Gaussian-distributed residuals, then the optimization problem of {tensor autoregression} can be written as follows,
\begin{equation}\label{tar_opt}
\begin{aligned}
\min_{\boldsymbol{\mu},\,\boldsymbol{W},\,\boldsymbol{G},\,\boldsymbol{U},\,\boldsymbol{V}}\quad&\frac{1}{2}\sum_{n=1}^{N}\sum_{t=d+1}^{T}\varepsilon_{n,t}^2 \\
\text{s.t.}\quad&\varepsilon_{n,t}=y_{n,t}-\mu_{n}-\boldsymbol{w}_{n}^\top\boldsymbol{G}(\boldsymbol{V}\otimes\boldsymbol{U})^\top\boldsymbol{x}_{t},
\end{aligned}
\end{equation}
where the lagged vector is $\boldsymbol{x}_{t}\triangleq\operatorname{vec}(\boldsymbol{X}_t)\in\mathbb{R}^{dN}$ with the time snapshot matrix $\boldsymbol{X}_t\triangleq[\boldsymbol{y}_{t-1}\quad\boldsymbol{y}_{t-2}\quad\cdots\quad\boldsymbol{y}_{t-d}]\in\mathbb{R}^{N\times d}$. 


In particular, real-world time series are such that deviations from their autoregressive trends may not be Gaussian-distributed, e.g., $\boldsymbol{\varepsilon}_{t}\sim\mathcal{N}(\boldsymbol{0},\boldsymbol{\Sigma})$, but may incorporate rare, large outliers, for which the quadratic loss of the tensor autoregression problem in Eq.~\eqref{tar_opt} is not appropriate anymore. In this case, using a robust loss function $\rho_{\delta,p}:\mathbb{R}\to\mathbb{R}_{\ge0}$ in Section~\ref{loss_section} can be used on the residuals $\varepsilon_{n,t}$ with the linear $\varepsilon_{n,t}$-constraint in Eq.~\eqref{tar_opt}. The optimization of \emph{robust tensor autoregression} is formulated as follows,
\begin{equation}\label{robust_tar_opt}
\begin{aligned}
\min_{\boldsymbol{\mu},\,\boldsymbol{W},\,\boldsymbol{G},\,\boldsymbol{U},\,\boldsymbol{V}}\quad&\sum_{n,t}\rho_{\delta,p}(\varepsilon_{n,t}). \\
\end{aligned}
\end{equation}

We start from this formula with the following considerations. In terms of practical implication, the formulated optimization can provide a robust estimation framework for real-world heavy-tailed and noisy data. In terms of methodological contribution, this work focuses on solving this nonconvex optimization resulting from nonconvex loss function and nonconvex decomposition.

\section{Robust Modeling of Heavy Tails}\label{loss_section}

In this section, we first present a Huber-type family of loss functions suitable for robust estimation and amenable for integration into the tensor regression framework outlined in \Cref{sec:tensor_autoregression}, which includes the Huber and log-Huber loss functions for modeling heavy-tailed residuals as endpoints. On the top of both losses, we then introduce a nonconvex smoothed robust loss function, which has the tail gradient bounded by the gradients of Huber and log-Huber losses. 
In \Cref{sec:associated_residual_distributions}, we discuss implicit assumptions made on the residual distribution for the respective loss function choices.


\subsection{Smoothed Robust Loss Functions} \label{sec:lossfunctions}
\begin{figure}[ht!]
\centering
\includegraphics[width = 0.38\textwidth]{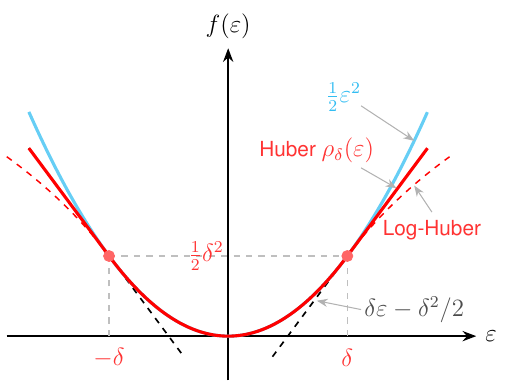}
\caption{Illustration of heavy-tailed noises and robust loss functions. Huber and log-Huber loss functions are with threshold $\delta>0$ in which both $(-\delta,\delta^2/2)$ and $(\delta,\delta^2/2)$ are the transition points of the curve.}
\label{huber_loss}
\end{figure}

For the choice of appropriate robust loss functions $\rho_{\delta,p}(\cdot)$ for tensor regression framework, both statistical and computational considerations are relevant: On the one hand, the loss function shall penalize large residuals, without overemphasizing large deviations as they might be due to unrepresentative, intermittent or anomalous outlier data. On the other hand, the resulting model parameter fitting optimization problem in Eq.~\eqref{robust_tar_opt} should be computationally tractable. The Huber loss function $\rho_{\delta,1}$ \cite{huber1964robust,huber2009robust}, defined for given smoothing parameter $\delta > 0$ by
\begin{equation} \label{eq:def:Huber}
  \rho_{\delta,1}(\varepsilon)\triangleq\begin{cases}
  \varepsilon^2/2, & \text{if $|\varepsilon|\leq\delta$,} \\
  \delta(|\varepsilon|-\delta/2), & \text{otherwise},
  \end{cases}
  \end{equation}
is a well-established choice to use in M-estimators in robust statistics as it is both statistically robust to heavy-tailed noise and outlier contamination and convex and continuously different, and thus computationally tractable \cite{huber2009robust}, see also \Cref{huber_loss}.
The Huber threshold $\delta > 0$ controls the transition point between the quadratic and linear regions, and can be interpreted as a robustness hyperparameter. Small $\delta$ places more residuals in the linear region, increasing resistance to large outliers at the cost of statistical efficiency under Gaussian noises, whereas for large $\delta$, the loss becomes less and less distinguishable from a squared $\ell_2$-loss more commonly used in regression problems with Gaussian residuals.

The linear tails of the Huber in Eq.~\eqref{eq:def:Huber} still give a considerable weight to residuals of large absolute values, raising the question on whether an even more attenuated weighting can be favorable for heavy-tailed residuals. Instead, we introduce a parametric family of robust loss functions in \Cref{huber_loss_def} that penalize heavy-tailed residuals to different degrees.

\begin{definition}[Generalized Huber loss function]\label{huber_loss_def}
Given the shape parameter $p \in [0, 1]$ and smoothing threshold $\delta > 0$, we define the associated Huber-type loss $\rho_{\delta,p}: \mathbb{R} \to \mathbb{R}_{\geq 0}$ as 
  \begin{equation}\label{smoothed_lp_log_loss}
    \rho_{\delta,p}(\varepsilon)\triangleq
    \begin{cases}
    \varepsilon^2/2, & \text{if $0\leq p\leq 1$, $|\varepsilon|\leq\delta$,}\\[8pt]
    \delta^2\bigl(\log(|\varepsilon|/\delta)+1/2\bigr), & \text{if $p=0$, $|\varepsilon|>\delta$,}\\[8pt]
    \dfrac{\delta^{2-p}}{p}|\varepsilon|^p+\left(\dfrac{1}{2}-\dfrac{1}{p}\right)\delta^2, & \text{if $0<p\leq 1$, $|\varepsilon|>\delta$.}\\[8pt]
    \end{cases}
    \end{equation}
\end{definition}
\Cref{huber_loss_def} coincides with Eq.~\eqref{eq:def:Huber} for $p=1$, while the loss function $\rho_{\delta,0}(\cdot)$ corresponds to the \emph{log-Huber} function with logarithmic growth beyond the smoothing parameter $\delta$ (\Cref{huber_loss}). This log-Huber endpoint connects to Huber's least-favorable distributions for scale estimation~\cite[Sec.~5.6]{huber2009robust}, see also \cite{LallBoyd-NonQuadraticLosses}. For $0 < p < 1$, the large-residual growth corresponds to the one of an $\ell_p$-quasi-norm, which interpolates between the Huber and log-Huber loss definitions \cite{Lerman-J-IMA2018}.

The endpoint $p=1$ of the family in \Cref{huber_loss_def} is computationally attractive. The convexity and piecewise-quadratic structure of the Huber loss permit an efficient quadratic programming reformulation for regression with affine residuals. Specifically, given design vectors and responses $\{(\boldsymbol{x}_i,y_i)\}_{i=1}^{n}\subseteq\mathbb{R}^{m}\times\mathbb{R}$, Huber regression solves the convex optimization problem \cite{mangasarian2000robust, boyd2004convex, sun2020adaptive}:
\begin{equation}\label{linear_reg_huber}
\min_{\boldsymbol{a}}\quad\sum_{i}\rho_{\delta,1}(y_{i}-\boldsymbol{a}^\top\boldsymbol{x}_i)
\end{equation}
where $\boldsymbol{a}\in\mathbb{R}^{m}$ is the regression coefficient vector. As established in \Cref{huber_loss_theorem}, auxiliary variables yield an exact reformulation with a convex quadratic objective and linear constraints, which can be solved efficiently using standard quadratic programming methods.

\begin{theorem}[Huber reformulation \cite{boyd2004convex}]\label{huber_loss_theorem}
For $p=1$, the Huber regression problem \eqref{linear_reg_huber} is equivalent to the convex quadratic programming such that
\begin{equation}
\begin{aligned}
\min_{\boldsymbol{a},\,\{\alpha_{i},\,\beta_{i}\}_{i\in[n]}}\quad&\sum_{i=1}^{n}\left(\frac{1}{2}\beta_i^2+\delta\alpha_i\right)\\
\text{s.t.}\quad&-\alpha_i\leq y_i-\boldsymbol{a}^\top\boldsymbol{x}_i-\beta_i\leq\alpha_i,\,\,\alpha_i\geq0,
\end{aligned}
\end{equation}
where slack variables $\beta_i\in\mathbb{R}$ and $\alpha_i\ge0$ capture the quadratic and linear regions, respectively.
\end{theorem}

For $0\leq p<1$, the losses in \Cref{huber_loss_def} are nonconvex, but remain continuously differentiable with uniformly bounded derivatives. Their sublinear tails give rise to derivatives that decay to zero as $|\varepsilon|\to\infty$, reducing the influence of extreme residuals. The following theorem quantifies this behavior across the entire family: the tail gradient magnitude lies between the decaying log-Huber gradient at $p=0$ and the constant Huber gradient at $p=1$.

\begin{figure*}[ht!]
\centering
\subfigure[Huber loss]{
    \centering
    \includegraphics[width = 0.3\textwidth]{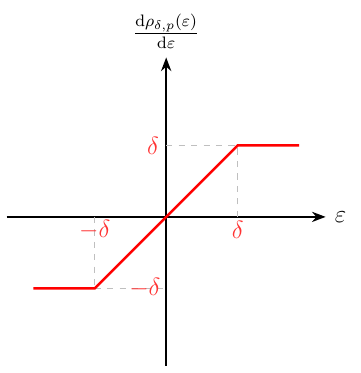}\label{gradient1}
}
\subfigure[Robust loss $p\in(0,1)$]{
    \centering
    \includegraphics[width = 0.3\textwidth]{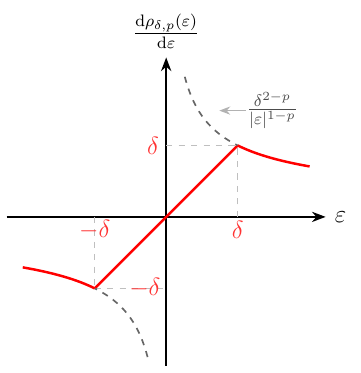}\label{gradient3}
}
\subfigure[Log-Huber loss]{
    \centering
    \includegraphics[width = 0.3\textwidth]{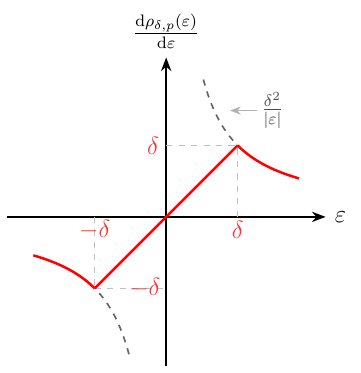}\label{gradient2}
}
\caption{Gradients of the unified robust loss function $\rho_{\delta,p}(\varepsilon)$ for the three representative regimes. (a) Huber loss ($p=1$): the gradient is piecewise linear with slope 1 in the quadratic region and saturates to $\pm\delta$ beyond the threshold. (b) Nonconvex smoothed robust loss ($0<p<1$) in which the tail gradient is bounded by the gradients of Huber and log-Huber losses. (c) Log-Huber loss ($p=0$): the tail gradient decays as $\pm\delta^2/|\varepsilon|$, progressively down-weighting large residuals.}
\label{gradient}
\end{figure*}

\begin{theorem}[Gradient bounds of robust loss family] \label{thm:gradient:bounds}
Let $\rho_{\delta,p}(\varepsilon): \mathbb{R} \to \mathbb{R}_{\ge0}$ be the smoothed robust loss function defined in Eq.~\eqref{smoothed_lp_log_loss} for a threshold $\delta\in\mathbb{R}^{+}$ and shape parameter $p \in [0, 1]$. Then, $\rho_{\delta,p}$ is continuously differentiable, and its first-order derivative satisfies the following properties.

\begin{enumerate}
\item[(I)] {(Exact piecewise form)} The first-order derivative $\rho_{\delta,p}'(\varepsilon)$ is
\begin{equation}\label{first_order_derivative}
\frac{\mathrm{d}\rho_{\delta,p}(\varepsilon)}{\mathrm{d}\varepsilon}=\begin{cases}
\varepsilon,&\text{if $|\varepsilon|\leq\delta$}, \\
\operatorname{sgn}(\varepsilon)\cdot\delta^{2-p}|\varepsilon|^{p-1},&\text{otherwise}, \\
\end{cases}
\end{equation}
with the sign function $\operatorname{sgn}(\varepsilon)=\varepsilon/|\varepsilon|$ and $\operatorname{sgn}(0)=0$.
\item[(II)] {(Tail regime boundedness)} For any residual in the tail region $|\varepsilon| > \delta$, the magnitude of the gradient as shown in Figure~\ref{gradient} is bounded between the log-Huber ($p=0$) and Huber ($p=1$) tail gradients:
    \begin{equation}
    {\delta^2}/{|\varepsilon|} \le \left| \rho_{\delta,p}'(\varepsilon) \right| \le \delta, \quad \forall p \in [0, 1].
    \end{equation}

\item[(III)] {(Global uniform bound)} The gradient magnitude achieves its supremum at the boundary $|\varepsilon| = \delta$, yielding a global uniform bound:
    \begin{equation}
    \sup_{\varepsilon \in \mathbb{R}} \left| \rho_{\delta,p}'(\varepsilon) \right| = \delta.
    \end{equation}
\end{enumerate}
\end{theorem}

The loss family in \Cref{huber_loss_def} is closely related to Barron's adaptive robust loss~\cite{barron2019ageneral}, which has the same tail growth orders when its shape parameter is set to $\alpha=p\in[0,1]$. Our construction uses an exactly quadratic core on $|\varepsilon|\leq\delta$, joined to the prescribed tails with a continuous first derivative at $|\varepsilon|=\delta$.

\subsection{Associated Residual Distributions}\label{sec:associated_residual_distributions}
We next examine the probabilistic interpretation of the loss family in \Cref{huber_loss_def}. Identifying the associated residual distributions clarifies how the choice of shape parameter translates into different assumptions about the frequency of large innovations. This connection follows from the likelihood interpretation of robust M-estimation~\cite{huber1964robust,huber2009robust}, and is used explicitly for parametric robust losses by Barron~\cite{barron2019ageneral}. Specifically, a loss $\rho$ defines the residual density
\begin{equation}\label{loss_induced_density}
f_{\rho}(\varepsilon)=\frac{1}{Z_{\rho}}\exp(-\rho(\varepsilon)),
\qquad
Z_{\rho}=\int_{\mathbb{R}}\exp(-\rho(u)) \mathrm{d}u,
\end{equation}
provided $Z_{\rho}<\infty$. Since $-\log f_{\rho}(\varepsilon)=\rho(\varepsilon)+\log Z_{\rho}$, minimizing the empirical loss with fixed loss parameters is equivalent to conditional maximum likelihood under independent scalar innovations with density $f_{\rho}$, conditioning on the initial observations. These densities thus provide working statistical models for interpreting the robust loss choices.

For $\rho=\rho_{\delta,p}$, denote the density and normalizing constant by $f_{\delta,p}$ and $Z_{\delta,p}$. At $p=1$, the \emph{Huber residual density} is
\begin{equation}\label{huber_density}
f_{\delta,1}(\varepsilon)
=\frac{1}{Z_{\delta,1}}
\begin{cases}
\exp(-\varepsilon^2/2), & \text{if $|\varepsilon|\leq\delta$,}\\[4pt]
\exp\{-\delta|\varepsilon|+\delta^2/2\}, & \text{otherwise.}
\end{cases}
\end{equation}
It has a Gaussian core and Laplace tails, and is the least favorable density in Huber's minimax robust location theory for the Gaussian contamination level corresponding to $\delta$~\cite{huber1964robust,huber2009robust}.

For $0<p<1$, the \emph{Gaussian-core exponential-power} density retains the Gaussian core and has tails
\begin{equation}\label{gc_ep_density}
f_{\delta,p}(\varepsilon)\propto
\exp\!\left(-\frac{\delta^{2-p}}{p}|\varepsilon|^p\right),
\quad |\varepsilon|>\delta.
\end{equation}
These stretched-exponential tails have the same form as those of generalized Gaussian (Subbotin) distributions~\cite{agro1995maximum,zhu2009properties}; smaller $p$ gives heavier tails at fixed $\delta$. For every $p\in(0,1]$ and $\delta>0$, the density is proper and has finite absolute moments of all positive orders.

Finally, for the log-Huber case corresponding to $p=0$, \eqref{smoothed_lp_log_loss} yields a residual distribution with density
\begin{equation}\label{gc_pareto_density}
f_{\delta,0}(\varepsilon)
=\frac{1}{Z_{\delta,0}}
\begin{cases}
\exp(-\varepsilon^2/2), & \text{if $|\varepsilon|\leq\delta$,}\\[4pt]
\exp(-\delta^2/2)\left(\dfrac{|\varepsilon|}{\delta}\right)^{-\delta^2}, & \text{otherwise.}
\end{cases}
\end{equation}
This \emph{Gaussian-core Pareto-tail} density is a symmetric Pareto-normal-Pareto-type model~\cite{ellis2003fitting} and is proper if and only if $\delta^2>1$. When proper, its $r$th absolute moment is finite if and only if $\delta^2>r+1$ for $r>0$; thus, compatibility with the covariance assumption in \Cref{var_def} requires $\delta^2>3$. The log-Huber loss itself remains well defined for every $\delta>0$, including $\delta=1$ used in the climate experiments, where the associated density cannot be normalized.

\section{Robust Tensor Autoregression}\label{method_section}

In this section, we introduce the robust tensor autoregression with nonconvex smoothed robust losses. 
From the perspective of robust statistics, we are motivated by the need for modeling real-world time series with deviations and large outliers from their autoregressive trends. To accommodate the heavy-tailed nature of the residuals $\varepsilon_{n,t}$, we use robust loss function $\rho_{\delta,p}:\mathbb{R}\to\mathbb{R}_{\ge0}$ to replace the $\ell_2$-norm loss. If the residuals are assumed independent with density $f_{\rho}(\varepsilon)$ in Eq.~\eqref{loss_induced_density}, then maximum likelihood estimation maximizes $\prod_{n,t}f_{\rho}(\varepsilon_{n,t})$, or equivalently minimizes $\sum_{n,t}\rho_{\delta,p}(\varepsilon_{n,t})$ up to constants independent of the model parameters.

\subsection{Nonconvex Optimization}

For the residuals and the objective of the robust tensor autoregression, we write
\begin{equation}\label{obj_F}
\begin{aligned}
\varepsilon_{n,t}(\boldsymbol\theta):=&y_{n,t}-\mu_n-\boldsymbol w_n^\top\boldsymbol G\,\mathrm{vec}(\boldsymbol U^\top\boldsymbol X_t\boldsymbol V), \\
\mathcal F(\boldsymbol\theta):=&\sum_{n=1}^{N}\sum_{t=d+1}^{T}\rho_{\delta,p}\big(\varepsilon_{n,t}(\boldsymbol\theta)\big),
\end{aligned}
\end{equation}
with $\boldsymbol\theta:=(\boldsymbol\mu,\boldsymbol W,\boldsymbol G,\boldsymbol U,\boldsymbol V)$.
To tackle the nonconvexity of $\mathcal F$, we employ an Iteratively Reweighted Least Squares (IRLS) framework. At iteration $\kappa\in\mathbb{Z}^{+}$, each residual is $\varepsilon_{n,t}^{(\kappa)}:=\varepsilon_{n,t}(\boldsymbol\theta^{(\kappa)})$ and the weights are
\begin{equation}\label{update_vartheta}
\vartheta_{n,t}^{(\kappa)}:=\vartheta\big(\varepsilon_{n,t}^{(\kappa)}\big),\quad
\vartheta(\varepsilon)
=\begin{cases}
1, & |\varepsilon|\le\delta,\\
\delta^{2-p}/|\varepsilon|^{2-p}, & \text{otherwise}.
\end{cases}
\end{equation}
The following lemma shows that these weights are exactly those obtained by matching the gradient of a weighted quadratic with the derivative of $\rho_{\delta,p}$, and that the resulting quadratic is a majorizer of the loss.

\begin{lemma}[IRLS weights and quadratic majorizer]\label{IRLS_weights_lemma}\label{lem:concave}\label{cor:major}
Let $p\in[0,1]$, $\delta>0$ and $\varphi_{\delta,p}(s):=\rho_{\delta,p}(\sqrt{s})$ for $s\ge0$. Then:
\begin{enumerate}
\item[(I)] (gradient matching) $\rho'_{\delta,p}(\varepsilon)=\vartheta(\varepsilon)\,\varepsilon$, i.e.,
$\frac{\mathrm{d}}{\mathrm{d}\varepsilon}\big(\vartheta\varepsilon^2/2\big)\big|_{\vartheta=\vartheta(\varepsilon_0),\,\varepsilon=\varepsilon_0}=\rho'_{\delta,p}(\varepsilon_0)$ for every $\varepsilon_0$; equivalently,
\begin{equation}\label{eq:vartheta:lemma}
\vartheta\,\varepsilon=\begin{cases}\varepsilon,&|\varepsilon|\le\delta,\\ \mathrm{sgn}(\varepsilon)\,\delta^{2-p}|\varepsilon|^{p-1},&\text{otherwise}.\end{cases}
\end{equation}
\item[(II)] (concavity) $\varphi_{\delta,p}\in C^1([0,\infty))$ is concave and $2\varphi'_{\delta,p}(\varepsilon^2)=\vartheta(\varepsilon)\in(0,1]$.
\item[(III)] (majorization) for all $\varepsilon,\varepsilon_0\in\mathbb R$,
\begin{equation}\label{eq:majorizer}
\rho_{\delta,p}(\varepsilon)\le\rho_{\delta,p}(\varepsilon_0)+\frac{\vartheta(\varepsilon_0)}{2}\big(\varepsilon^2-\varepsilon_0^2\big),
\end{equation}
with equality at $\varepsilon=\varepsilon_0$; both sides have the same derivative $\rho'_{\delta,p}(\varepsilon_0)$ there.
\item[(IV)] (regularity) $|\rho'_{\delta,p}|\le\delta$ and $\rho'_{\delta,p}$ is $1$-Lipschitz on $\mathbb R$.
\end{enumerate}
\end{lemma}
\begin{proof}
(I) For $|\varepsilon|\le\delta$, $\vartheta=1$ and $\rho'_{\delta,p}(\varepsilon)=\varepsilon$. For $|\varepsilon|>\delta$, $\vartheta\varepsilon=\delta^{2-p}|\varepsilon|^{p-2}\varepsilon=\mathrm{sgn}(\varepsilon)\delta^{2-p}|\varepsilon|^{p-1}=\rho'_{\delta,p}(\varepsilon)$ by Eq.~\eqref{first_order_derivative} (Theorem~\ref{thm:gradient:bounds}).

(II) For $s\le\delta^2$: $\varphi(s)=s/2$, $\varphi'(s)=1/2$. For $s>\delta^2$ and $0<p\le1$: $\varphi(s)=\frac{\delta^{2-p}}{p}s^{p/2}+(\frac12-\frac1p)\delta^2$, so $\varphi'(s)=\frac12\delta^{2-p}s^{-(2-p)/2}$; for $p=0$: $\varphi(s)=\delta^2(\frac12\log(s/\delta^2)+\frac12)$ and $\varphi'(s)=\delta^2/(2s)$, i.e., the same formula with $p=0$. At $s=\delta^2$ both branches have value $\delta^2/2$ and derivative $1/2$, so $\varphi\in C^1$. Since $-(2-p)/2<0$, $\varphi'$ is non-increasing on $(\delta^2,\infty)$ and equals the constant $1/2$ on $[0,\delta^2]$; hence $\varphi'$ is non-increasing on $[0,\infty)$ and $\varphi$ is concave. Finally $2\varphi'(\varepsilon^2)=\vartheta(\varepsilon)$ by the formulas above and $\vartheta\in(0,1]$ by Eq.~\eqref{update_vartheta}.

(III) A concave function lies below its tangent: $\varphi(s)\le\varphi(s_0)+\varphi'(s_0)(s-s_0)$. Setting $s=\varepsilon^2$, $s_0=\varepsilon_0^2$ and using (II) gives Eq.~\eqref{eq:majorizer}. The right-hand side has derivative $\vartheta(\varepsilon_0)\varepsilon_0=\rho'_{\delta,p}(\varepsilon_0)$ at $\varepsilon_0$ by (I).

(IV) For $|\varepsilon|\le\delta$, $|\rho'|=|\varepsilon|\le\delta$; for $|\varepsilon|>\delta$, $|\rho'|=\delta(\delta/|\varepsilon|)^{1-p}\le\delta$. The map $\rho'_{\delta,p}$ is continuous (both branches equal $\delta$ at $\varepsilon=\delta$) and piecewise $C^1$; on the tail its derivative has magnitude $(1-p)(\delta/|\varepsilon|)^{2-p}\le1-p\le1$, and on the core it equals $1$. Hence it is $1$-Lipschitz.
\end{proof}


We define $\mathcal S^{(\kappa)}$ as follows,
\begin{equation}\label{surrogate_S}
\mathcal S^{(\kappa)}(\boldsymbol\theta):=\sum_{n,t}\Big[\rho_{\delta,p}\big(\varepsilon_{n,t}^{(\kappa)}\big)+\frac{\vartheta_{n,t}^{(\kappa)}}{2}\Big(\varepsilon_{n,t}(\boldsymbol\theta)^2-\big(\varepsilon_{n,t}^{(\kappa)}\big)^2\Big)\Big].
\end{equation}
By Lemma~\ref{IRLS_weights_lemma}(III), $\mathcal F(\boldsymbol\theta)\le\mathcal S^{(\kappa)}(\boldsymbol\theta)$ for all $\boldsymbol\theta$, with equality at $\boldsymbol\theta=\boldsymbol\theta^{(\kappa)}$. Up to a constant, $\mathcal S^{(\kappa)}$ equals the weighted least-squares objective $\frac12\sum_{n,t}\vartheta_{n,t}^{(\kappa)}\varepsilon_{n,t}(\boldsymbol\theta)^2$. Therefore, any $\boldsymbol\theta^{(\kappa+1)}$ with $\mathcal S^{(\kappa)}(\boldsymbol\theta^{(\kappa+1)})\le\mathcal S^{(\kappa)}(\boldsymbol\theta^{(\kappa)})$ satisfies
\begin{equation}\label{eq:monotone}
\mathcal F(\boldsymbol\theta^{(\kappa+1)})\le\mathcal S^{(\kappa)}(\boldsymbol\theta^{(\kappa+1)})\le\mathcal S^{(\kappa)}(\boldsymbol\theta^{(\kappa)})=\mathcal F(\boldsymbol\theta^{(\kappa)}).
\end{equation}
In the alternating scheme below, the weighted least squares problem is solved over one block at a time, with all other blocks fixed; the same argument applies with $\boldsymbol\theta$ varying only in that block (Section~\ref{sec:convergence}).

Even for the convex Huber loss ($p=1$), the objective $\mathcal F$ in Eq.~\eqref{obj_F} is nonconvex in $\boldsymbol\theta$, because the residuals $\varepsilon_{n,t}(\boldsymbol\theta)$ are multilinear in the Tucker factors with multi-linear rank $(R_w,R_u,R_v)$; for $p<1$ the loss itself is nonconvex as well. Here the residuals in Eq.~\eqref{obj_F} agree with the constraint because $(\boldsymbol V\otimes\boldsymbol U)^\top\boldsymbol x_t=\operatorname{vec}(\boldsymbol U^\top\boldsymbol X_t\boldsymbol V)$, which follows from Lemma~\ref{kron_lemma} \cite{golub2013matrix}.

\begin{lemma}\label{kron_lemma}
For any matrices $\boldsymbol{A}\in\mathbb{R}^{m\times n}$, $\boldsymbol{X}\in\mathbb{R}^{n\times p}$, and $\boldsymbol{B}\in\mathbb{R}^{p\times q}$, it holds that $\operatorname{vec}(\boldsymbol{A}\boldsymbol{X}\boldsymbol{B})=(\boldsymbol{B}^\top\otimes\boldsymbol{A})\operatorname{vec}(\boldsymbol{X})$.
\end{lemma}

We solve this problem by alternating minimization over the five blocks $Z_1=\boldsymbol\mu$, $Z_2=\boldsymbol W$, $Z_3=\boldsymbol G$, $Z_4=\boldsymbol U$, $Z_5=\boldsymbol V$, updated cyclically in this order. Let $\boldsymbol\theta^{(\gamma)}$ be the iterate at the beginning of cycle $\gamma$, and let $\boldsymbol\theta^{(\gamma,j)}$ be the iterate just before the $j$-th block is updated, so that $\boldsymbol\theta^{(\gamma,1)}=\boldsymbol\theta^{(\gamma)}$ and $\boldsymbol\theta^{(\gamma,6)}=\boldsymbol\theta^{(\gamma+1)}$. The update of the $j$-th block is
\begin{equation}\label{block_updates}
Z_j^{(\gamma+1)}:=\mathrm{IRLS}_{Z_j}\big(\mathcal F;\ \boldsymbol\theta^{(\gamma,j)}\big),\qquad j=1,\dots,5,
\end{equation}
where $\boldsymbol\theta^{(\gamma,j+1)}$ is $\boldsymbol\theta^{(\gamma,j)}$ with its $j$-th block replaced by $Z_j^{(\gamma+1)}$.
Here $\mathrm{IRLS}_{Z}(\mathcal F;\boldsymbol\theta_{\rm old})$ denotes one IRLS (majorization--minimization) update of the block $Z$ with all other blocks fixed at their latest values: the weights in Eq.~\eqref{update_vartheta} are recomputed from the residuals at $\boldsymbol\theta_{\rm old}$, and the resulting weighted least-squares surrogate $\mathcal S^{(\kappa)}$ in Eq.~\eqref{surrogate_S}, restricted to the block $Z$, is minimized exactly for $\boldsymbol\mu$ and the rows of $\boldsymbol W$ (Eqs.~\eqref{solution_to_mu} and~\eqref{solution_to_W}), and by at least one conjugate gradient (CG) iteration warm-started at $Z_{\rm old}$ for $\boldsymbol G$, $\boldsymbol U$ and $\boldsymbol V$. This update does not solve the nonconvex block subproblem to optimality, but by Eq.~\eqref{eq:monotone} it guarantees $\mathcal F(\boldsymbol\theta_{\rm new})\le\mathcal F(\boldsymbol\theta_{\rm old})$ (Theorem~\ref{thm:conv}); see Section~\ref{subproblem_solvers} for the explicit solvers.

\subsection{Subproblem Solvers}\label{subproblem_solvers}

\subsubsection{$\boldsymbol{\mu}$-Subproblem}

The decision vector $\boldsymbol{\mu}\in\mathbb{R}^{N}$ is the intercept vector of robust tensor autoregression, representing the trends of $N$ time series. The $\boldsymbol{\mu}$-subproblem is separable across different time series. Thus, the optimization of $\mu_n,\forall n\in[N]$ can be written as $\min_{\mu_n}\,\sum_{t}\rho_{\delta,p}\left(c_{n,t}-\mu_n\right)$ with
$\boldsymbol{c}_{t}=\{c_{n,t}\}_{n\in[N]}\triangleq\boldsymbol{y}_{t}-\boldsymbol{W}\boldsymbol{G}\operatorname{vec}(\boldsymbol{U}^\top\boldsymbol{X}_t\boldsymbol{V})\in\mathbb{R}^{N}$ for $t\in[d+1,T]$. 
The IRLS method has an iterative process for solving the $\boldsymbol{\mu}$-subproblem. For iteration $\kappa\in\mathbb{Z}^{+}$, the solution to the weighted least squares problem:
\begin{equation}
\min_{\boldsymbol{\mu}}\,\frac{1}{2}\sum_{t}(\boldsymbol{c}_t-\boldsymbol{\mu})^\top\operatorname{diag}(\boldsymbol{\vartheta}_{t}^{(\kappa)})(\boldsymbol{c}_t-\boldsymbol{\mu})
\end{equation}
is
\begin{equation}\label{solution_to_mu}
\begin{aligned}
\boldsymbol{\mu}^{(\kappa)}:=\Bigl(\sum_{t}\operatorname{diag}(\boldsymbol{\vartheta}_{t}^{(\kappa)})\Bigr)^{-1}\Bigl(\sum_{t}\operatorname{diag}(\boldsymbol{\vartheta}_{t}^{(\kappa)})\boldsymbol{c}_t\Bigr).
\end{aligned}
\end{equation}

The weight vector $\boldsymbol{\vartheta}_{t}^{(\kappa)}=\{\vartheta_{n,t}^{(\kappa)}\}_{n\in[N]}\in\mathbb{R}^{N}$ is updated element-wise by Eq.~\eqref{update_vartheta}. Suppose the latest residuals $\varepsilon_{n,t}^{(\kappa)}=c_{n,t}-\mu_{n}^{(\kappa)}$, in the case of relatively large absolute residuals $|\varepsilon_{n,t}^{(\kappa)}|>\delta$, we update the elements of weight vector $\boldsymbol{\vartheta}_{t}^{(\kappa)}$ by
$\vartheta_{n,t}^{(\kappa)}=\delta^{2-p}/|\varepsilon_{n,t}^{(\kappa)}|^{2-p}$; otherwise, we let $\vartheta_{n,t}^{(\kappa)}=1$.

As an alternative, in the case of $p=1$ with Huber loss function, the $\boldsymbol{\mu}$-subproblem can be converted into a convex optimization using slack vectors $\{\boldsymbol{\alpha}_t,\,\boldsymbol{\beta}_t\}_{t}$ (see Theorem~\ref{huber_loss_theorem}), which is formulated as follows,
\begin{equation}\label{opt_wrt_mu}
\begin{aligned}
\min_{\boldsymbol{\mu},\,\{\boldsymbol{\alpha}_t,\,\boldsymbol{\beta}_t\}_{t}}\quad&\frac{1}{2}\sum_{t}(\|\boldsymbol{\beta}_t\|_2^2+2\delta\|\boldsymbol{\alpha}_t\|_1) \\
\text{s.t.}\quad&\boldsymbol{\varepsilon}_{t}=\boldsymbol{y}_{t}-\boldsymbol{\mu}-\boldsymbol{W}\boldsymbol{G}\operatorname{vec}(\boldsymbol{U}^\top\boldsymbol{X}_t\boldsymbol{V}),&\forall t, \\
&-\boldsymbol{\alpha}_t\leq\boldsymbol{\varepsilon}_{t}-\boldsymbol{\beta}_t\leq\boldsymbol{\alpha}_t,\quad\boldsymbol{\alpha}_t\geq 0,&\forall t, \\
\end{aligned}
\end{equation}
which can be resolved with an exact interior-point method.

\subsubsection{$\boldsymbol{W}$-Subproblem}

The $\boldsymbol{W}$-subproblem is separable across the rows of matrix $\boldsymbol{W}\in\mathbb{R}^{N\times R_w}$:
\begin{equation}
\min_{\boldsymbol{w}_n}\,\sum_{t}\rho_{\delta,p}\bigl(y_{n,t}-\mu_n-\boldsymbol{w}_n^\top\boldsymbol{\psi}_t\bigr)
\end{equation}
where $\boldsymbol{\psi}_t\triangleq\boldsymbol{G}\operatorname{vec}(\boldsymbol{U}^\top\boldsymbol{X}_t\boldsymbol{V})\in\mathbb{R}^{R_w}$.


When using the IRLS, the solution to the weighted least squares of $\boldsymbol{w}_n^{(\kappa)}$ at the $\kappa$-th iteration is written as follows,
\begin{equation}\label{solution_to_W}
\begin{aligned}
\boldsymbol{w}_n^{(\kappa)}:=&\arg\min_{\boldsymbol{w}_n}\,\frac{1}{2}\sum_{t}\vartheta_{n,t}^{(\kappa)}\left(y_{n,t}-\mu_n-\boldsymbol{w}_n^\top\boldsymbol{\psi_{t}}\right)^2 \\
=&\Bigl(\sum_{t}\vartheta_{n,t}^{(\kappa)}\boldsymbol{\psi}_t\boldsymbol{\psi}_t^\top)\Bigr)^{-1}\Bigl(\sum_{t}\vartheta_{n,t}^{(\kappa)}\boldsymbol{\psi}_t(y_{n,t}-\mu_{n})\Bigr).
\end{aligned}
\end{equation}

Taking the rows of $\boldsymbol{W}$ together, the optimization of weighted least squares problem in IRLS becomes
\begin{equation}
\min_{\boldsymbol{W}}\,\frac{1}{2}\sum_{t}(\boldsymbol{y}_t-\boldsymbol{\mu}-\boldsymbol{W}\boldsymbol{\psi}_t)^\top\operatorname{diag}(\boldsymbol{\vartheta}_{t}^{(\kappa)})(\boldsymbol{y}_t-\boldsymbol{\mu}-\boldsymbol{W}\boldsymbol{\psi}_t).
\end{equation}
Letting the first-order derivative of this objective function with respect to $\boldsymbol{W}$ equal to zero leads to a generalized Sylvester equation:
\begin{equation}
\begin{aligned}
\sum_{t}\operatorname{diag}(\boldsymbol{\vartheta}_{t}^{(\kappa)})\boldsymbol{W}\boldsymbol{\psi}_t\boldsymbol{\psi}_t^\top
=\sum_{t}\operatorname{diag}(\boldsymbol{\vartheta}_{t}^{(\kappa)})(\boldsymbol{y}_t-\boldsymbol{\mu})\boldsymbol{\psi}_t^\top,
\end{aligned}
\end{equation}
which can be solved by numerical optimization methods.


\subsubsection{$\boldsymbol{G}$-Subproblem}

When using IRLS, the weighted least squares problem associated with the decision matrix $\boldsymbol{G}\in\mathbb{R}^{R_w\times(R_u R_v)}$ at the $\kappa$-th iteration is formulated as follows,
\begin{equation}
\min_{\boldsymbol{G}}\,\mathcal{E}^{(\kappa)}\triangleq\frac{1}{2}\sum_{n,t}\vartheta_{n,t}^{(\kappa)}\bigl(y_{n,t}-\mu_{n}-\boldsymbol{w}_n^\top\boldsymbol{G}\boldsymbol{\zeta}_{t}\bigr)^2
\end{equation}
with $\boldsymbol{\zeta}_{t}\triangleq\operatorname{vec}(\boldsymbol{U}^\top\boldsymbol{X}_t\boldsymbol{V})\in\mathbb{R}^{R_uR_v}$.

Since this subproblem is a quadratic optimization, it can be optimized by letting the first-order derivative of the objective $\mathcal{E}^{(\kappa)}$ be zero, i.e., $\nabla_{\boldsymbol{G}}\mathcal{E}^{(\kappa)}=\boldsymbol{0}$. Thus, we have

\begin{equation}\label{sylvester_eq_G}
\begin{aligned}
&\sum_{t}\boldsymbol{W}^\top\operatorname{diag}(\boldsymbol{\vartheta}_{t}^{(\kappa)})\boldsymbol{W}\boldsymbol{G}\boldsymbol{\zeta}_{t}\boldsymbol{\zeta}_t^\top \\
=&\sum_{t}\boldsymbol{W}^\top\operatorname{diag}(\boldsymbol{\vartheta}_{t}^{(\kappa)})(\boldsymbol{y}_t-\boldsymbol{\mu})\boldsymbol{\zeta}_t^\top,
\end{aligned}
\end{equation}
where $T-d$ terms of the left-hand side of the generalized Sylvester equation make it challenging to obtain a closed-form solution to $\boldsymbol{G}$ directly. To resolve the generalized Sylvester equation, we use the CG method to approximate the exact solution. Without loss of generality, we provide the CG-based IRLS method with the given expression in Lemma~\ref{sylvester_eq_lemma}.

\begin{lemma}\label{sylvester_eq_lemma}
For $i\in[h]$, let $\boldsymbol{A}_{i}\in\mathbb{R}^{m\times m}$, $\boldsymbol{B}_{i}\in\mathbb{R}^{n\times n}$, and $\boldsymbol{C}\in\mathbb{R}^{m\times n}$. The generalized Sylvester equation such that
\begin{equation}
\begin{aligned}
\sum_{i=1}^{h}\boldsymbol{A}_{i}\boldsymbol{\Phi}\boldsymbol{B}_i=\boldsymbol{C}\,\Leftrightarrow\,\Bigl(\sum_{i=1}^{h}\boldsymbol{B}_i^\top\otimes\boldsymbol{A}_i\Bigr)\operatorname{vec}(\boldsymbol{\Phi})=\operatorname{vec}(\boldsymbol{C}),
\end{aligned}
\end{equation}
in $\boldsymbol{\Phi}\in\mathbb{R}^{m\times n}$ can be solved efficiently by using the CG method, provided the Kronecker-sum matrix $\sum_{i=1}^{h}(\boldsymbol{B}_{i}^\top\otimes\boldsymbol{A}_i)\in\mathbb{R}^{(mn)\times(mn)}$ is symmetric and positive definite.
\end{lemma}

Following Lemma~\ref{sylvester_eq_lemma}, we define the general form of Sylvester equation with weights $\vartheta_{i}^{(\kappa)},i\in[h]$ as follows,
\begin{equation}\label{general_sylvester_eq}
\boldsymbol{\Phi}^{(\kappa)}:=\Bigl\{\boldsymbol{\Phi}:\mathcal{P}(\boldsymbol{\Phi};\{\vartheta_{i}^{(\kappa)}\}_{i\in[h]})\triangleq \sum_{i=1}^{h}\vartheta_{i}^{(\kappa)}\boldsymbol{A}_i\boldsymbol{\Phi}\boldsymbol{B}_i=\boldsymbol{C}\Bigr\},
\end{equation}
where we develop a CG method for solving this Sylvester equation. The weighted least squares and weight updates are written as an iterative process in Algorithm~\ref{cg_irls_algo} with the CG-based IRLS. Thus, Algorithm~\ref{cg_irls_algo} can be used to solve the $\boldsymbol{G}$-subproblem directly. The left-hand side of the generalized Sylvester equation in Eq.~\eqref{sylvester_eq_G} is written as follows,
\begin{equation}
\mathcal{P}(\boldsymbol{G};\{\boldsymbol{\vartheta}_{t}^{(\kappa)}\}_{t})=\sum_{t}\boldsymbol{W}^\top\operatorname{diag}(\boldsymbol{\vartheta}_t^{(\kappa)})\boldsymbol{W}\boldsymbol{G}\boldsymbol{\zeta}_t\boldsymbol{\zeta}_t^\top,
\end{equation}
while the right-hand side of Eq.~\eqref{sylvester_eq_G} involves $T-d$ constant terms.

\begin{algorithm}[h]
\caption{CG-Based IRLS}
\label{cg_irls_algo}
\begin{algorithmic}[1]
\STATE \textbf{Input:} $\boldsymbol{A}_i,\boldsymbol{B}_i,i\in[h]$, the current block value $\boldsymbol{\Phi}_{\rm cur}$, tolerance $\epsilon_{\rm CG}\in(0,1)$, and iteration limits $K_{\max},\ell_{\max}$. 
\STATE Set $\kappa=0$ and $\boldsymbol{\Phi}:=\boldsymbol{\Phi}_{\rm cur}$. 
\STATE Initialize the weights $\vartheta_{i}$ by Eq.~\eqref{update_vartheta} from the residuals of the full model at $\boldsymbol{\Phi}$, for all $i\in[h]$. 
\WHILE{$\kappa<K_{\max}$ and not converged} 
\STATE Compute the right-hand side $\boldsymbol{C}:=\boldsymbol{C}(\{\vartheta_{i}\}_{i\in[h]})$ for the current weights. 
\STATE Warm start: $\boldsymbol{\Phi}_0:=\boldsymbol{\Phi}$ and $\boldsymbol{\phi}_0:=\operatorname{vec}(\boldsymbol{\Phi}_0)$. 
\STATE Compute the initial residual vector $\boldsymbol{r}_0:=\operatorname{vec}\bigl(\boldsymbol{C}-\mathcal{P}(\boldsymbol{\Phi}_0;\{\vartheta_{i}\}_{i\in[h]})\bigr).$
\STATE Let the initial search direction vector $\boldsymbol{q}_0:=\boldsymbol{r}_0$ and set $\ell=0$.
\WHILE{$\|\boldsymbol{r}_{\ell}\|_2>\epsilon_{\rm CG}\|\boldsymbol{r}_0\|_2$ and $\ell<\ell_{\max}$} 
\STATE Convert $\boldsymbol{q}_{\ell}$ into matrix $\boldsymbol{Q}_{\ell}$.
\STATE Compute step size $$\displaystyle\alpha_{\ell}:=\frac{\boldsymbol{r}_{\ell}^\top\boldsymbol{r}_{\ell}}{\boldsymbol{q}_{\ell}^\top\operatorname{vec}(\mathcal{P}(\boldsymbol{Q}_{\ell};\{\vartheta_{i}\}_{i\in[h]}))}.$$
\STATE Update the decision vector $\boldsymbol{\phi}_{\ell+1}:=\boldsymbol{\phi}_{\ell}+\alpha_{\ell}\boldsymbol{q}_{\ell}$.
\STATE Update the residual vector $$\boldsymbol{r}_{\ell+1}:=\boldsymbol{r}_{\ell}-\alpha_{\ell}\operatorname{vec}(\mathcal{P}(\boldsymbol{Q}_{\ell};\{\vartheta_{i}\}_{i\in[h]})).$$
\STATE Compute coefficient $\displaystyle\beta_{\ell}:=\frac{\boldsymbol{r}_{\ell+1}^\top\boldsymbol{r}_{\ell+1}}{\boldsymbol{r}_{\ell}^\top\boldsymbol{r}_{\ell}}$.
\STATE Update $\boldsymbol{q}_{\ell+1}:=\boldsymbol{r}_{\ell+1}+\beta_{\ell}\boldsymbol{q}_{\ell}$.
\STATE Update $\ell:=\ell+1$.
\ENDWHILE
\STATE Convert $\boldsymbol{\phi}_{\ell}$ into matrix $\boldsymbol{\Phi}$. 
\STATE Update weights $\vartheta_{i}$ by referring to Eq.~\eqref{update_vartheta} for all $i\in[h]$, using the residuals of the full model at the new $\boldsymbol{\Phi}$. 
\STATE Update $\kappa:=\kappa+1$.
\ENDWHILE
\STATE \textbf{Return:} Decision matrix $\boldsymbol{\Phi}$.
\end{algorithmic}
\end{algorithm}

\subsubsection{$\boldsymbol{U}$-Subproblem}

When using IRLS, minimizing the weighted least squares with respect to $\boldsymbol{U}\in\mathbb{R}^{N\times R_u}$ is converted into finding $\nabla_{\boldsymbol{U}}\mathcal{E}^{(\kappa)}=\boldsymbol{0}$. Since writing down the formula of $\nabla_{\boldsymbol{U}}\mathcal{E}^{(\kappa)}$ is complicated by the Kronecker product, we utilize the property in Lemma~\ref{kron_derivative_lemma}. As a result, we have the following generalized Sylvester equation:
\begin{equation}\label{drivative_U}
\sum_{t}\boldsymbol{X}_t\boldsymbol{V}\mathcal{M}_{R_u\times R_v}^\top(\boldsymbol{\xi}_t)=\sum_{t}\boldsymbol{X}_t\boldsymbol{V}\mathcal{M}_{R_u\times R_v}^\top(\boldsymbol{\xi}_t^{\star}),
\end{equation}
with
\begin{equation}\label{xi_def}
\begin{aligned}
\boldsymbol{\xi}_{t}&\triangleq\boldsymbol{G}^\top\boldsymbol{W}^\top\operatorname{diag}(\boldsymbol{\vartheta}_t^{(\kappa)})\boldsymbol{W}\boldsymbol{G}\operatorname{vec}(\boldsymbol{U}^\top\boldsymbol{X}_t\boldsymbol{V})\in\mathbb{R}^{R_uR_v}, \\
\boldsymbol{\xi}_{t}^{\star}&\triangleq\boldsymbol{G}^\top\boldsymbol{W}^\top\operatorname{diag}(\boldsymbol{\vartheta}_{t}^{(\kappa)})(\boldsymbol{y}_t-\boldsymbol{\mu})\in\mathbb{R}^{R_uR_v}, \\
\end{aligned}
\end{equation}
where $\mathcal{M}_{R_u\times R_v}(\cdot)$ is the operator that converts the vector of length $R_uR_v$ into a matrix of size $R_u\times R_v$. The approximated solution to this generalized Sylvester equation can be obtained by the CG method in Algorithm~\ref{cg_irls_algo}.

\begin{lemma}\label{kron_derivative_lemma}
For any $\boldsymbol{A}\in\mathbb{R}^{n\times (r_1r_2)}$, $\boldsymbol{U}\in\mathbb{R}^{p\times r_1}$, $\boldsymbol{V}\in\mathbb{R}^{q\times r_2}$, and $\boldsymbol{x}\in\mathbb{R}^{pq}$, the first-order partial derivatives of the function $f=\frac{1}{2}\|\boldsymbol{A}(\boldsymbol{V}\otimes\boldsymbol{U})^\top\boldsymbol{x}\|_2^2$ with respect to $\boldsymbol{U}$ and $\boldsymbol{V}$ are given by
\begin{equation}\label{grad_u}
\nabla_{\boldsymbol{U}}f=\mathcal{M}_{p\times q}(\boldsymbol{x})\boldsymbol{V}\mathcal{M}_{r_1\times r_2}^\top\left(\boldsymbol{A}^\top\boldsymbol{A}(\boldsymbol{V}\otimes\boldsymbol{U})^\top\boldsymbol{x}\right),
\end{equation}
and
\begin{equation}\label{grad_v}
\nabla_{\boldsymbol{V}}f=\mathcal{M}_{p\times q}^\top(\boldsymbol{x})\boldsymbol{U}\mathcal{M}_{r_1\times r_2}\left(\boldsymbol{A}^\top\boldsymbol{A}(\boldsymbol{V}\otimes\boldsymbol{U})^\top\boldsymbol{x}\right),
\end{equation}
respectively.

\end{lemma}

\begin{proof}
Lemma~\ref{kron_derivative_lemma} establishes the explicit closed-form gradient expressions for the quadratic objective function $f$. Let
$\boldsymbol{z}\triangleq(\boldsymbol{V}\otimes\boldsymbol{U})^\top\boldsymbol{x}=\operatorname{vec}(\boldsymbol{U}^\top\boldsymbol{X}\boldsymbol{V})\in\mathbb{R}^{r_1r_2}$ with $\boldsymbol{X}\triangleq\mathcal{M}_{p\times q}(\boldsymbol{x})\in\mathbb{R}^{p\times q}$. The objective function can be written as $f=\frac{1}{2}\boldsymbol{z}^\top\boldsymbol{A}^\top\boldsymbol{A}\boldsymbol{z}$. Taking the differential of $f$ via the chain rule yields
\begin{equation}
\mathrm{d}f=\boldsymbol{z}^\top\boldsymbol{A}^\top\boldsymbol{A}\mathrm{d}\boldsymbol{z},\quad\mathrm{d}\boldsymbol{z}=\operatorname{vec}(\mathrm{d}\boldsymbol{U}^\top\boldsymbol{X}\boldsymbol{V}+\boldsymbol{U}^\top\boldsymbol{X}\mathrm{d}\boldsymbol{V}).
\end{equation}

Let $\boldsymbol{H}\triangleq\mathcal{M}_{r_1\times r_2}(\boldsymbol{A}^\top\boldsymbol{A}\boldsymbol{z})\in\mathbb{R}^{r_1\times r_2}$. By applying the Frobenius inner-product identity rule and cyclic permutations of the trace operator, the differential $\mathrm{d}f$ becomes
\begin{equation}
\begin{aligned}
\mathrm{d}f&=\operatorname{vec}(\boldsymbol{H})^\top\operatorname{vec}(\mathrm{d}\boldsymbol{U}^\top\boldsymbol{X}\boldsymbol{V}+\boldsymbol{U}^\top\boldsymbol{X}\mathrm{d}\boldsymbol{V}) \\
&=\operatorname{tr}(\boldsymbol{H}^\top\mathrm{d}\boldsymbol{U}^\top\boldsymbol{X}\boldsymbol{V})+\operatorname{tr}(\boldsymbol{H}^\top\boldsymbol{U}^\top\boldsymbol{X}\mathrm{d}\boldsymbol{V}) \\
&=\operatorname{tr}((\boldsymbol{X}\boldsymbol{V}\boldsymbol{H}^\top)^\top\mathrm{d}\boldsymbol{U})+\operatorname{tr}((\boldsymbol{X}^\top\boldsymbol{U}\boldsymbol{H})^\top\mathrm{d}\boldsymbol{V}).
\end{aligned}
\end{equation}

As a result, we have
\begin{equation}
\nabla_{\boldsymbol{U}}f=\frac{\mathrm{d}f}{\mathrm{d}\boldsymbol{U}}=\boldsymbol{X}\boldsymbol{V}\boldsymbol{H}^\top,\quad\nabla_{\boldsymbol{V}}f=\frac{\mathrm{d}f}{\mathrm{d}\boldsymbol{V}}=\boldsymbol{X}^\top\boldsymbol{U}\boldsymbol{H}.
\end{equation}

Therefore, the first-order partial derivatives with respect to \(\boldsymbol{U}\) and \(\boldsymbol{V}\) are given by Eqs.~\eqref{grad_u} and \eqref{grad_v}, respectively.

\end{proof}

In Eq.~\eqref{drivative_U}, the generalized Sylvester equation involves complicated algebraic operators in the multi-linear combination, making the CG computationally costly. To improve the scalability of CG-based IRLS methods for resolving the $\boldsymbol{U}$-subproblem, we develop an efficient computation strategy for the left-hand side of the generalized Sylvester equation, denoted by $\mathcal{P}(\boldsymbol{U};\{\boldsymbol{\vartheta}_{t}^{(\kappa)}\}_t)$, using the Einstein summation.

\begin{figure*}[h!]
\centering
\includegraphics[width=0.85\textwidth]{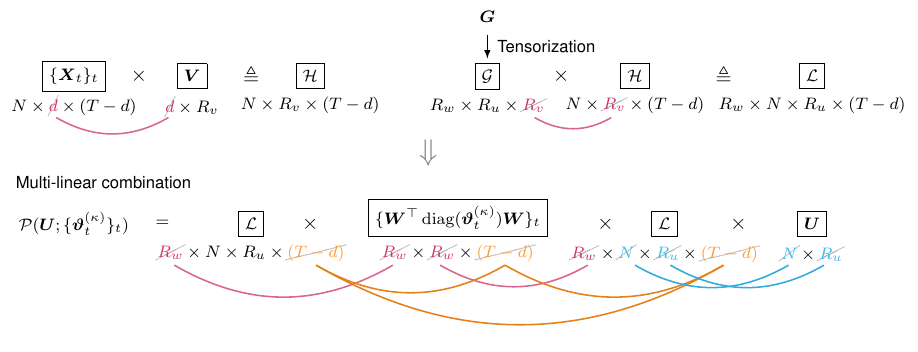}
\caption{Illustration of computing the left-hand side of the generalized Sylvester equation with respect to the decision matrix $\boldsymbol{U}$. Note that the multiplication operations are implemented by Einstein summation. To facilitate computations, the auxiliary tensors include $\mathcal{H}\in\mathbb{R}^{N\times R_v\times (T-d)}$ and $\mathcal{L}\in\mathbb{R}^{R_w\times N\times R_u\times (T-d)}$.}
\label{multi_graph_U}
\end{figure*}

Figure~\ref{multi_graph_U} shows the computational pipeline used to evaluate the multi-linear combination $\mathcal{P}(\boldsymbol{U};\{\boldsymbol{\vartheta}_{t}^{(\kappa)}\}_{t})$ for the $\boldsymbol{U}$-subproblem, avoiding the explicit construction of the Kronecker product $\boldsymbol{V}\otimes\boldsymbol{U}$. The pipeline proceeds in three stages. First, the lagged observation tensor $\{\boldsymbol{X}_t\}\in\mathbb{R}^{N\times d\times (T-d)}_t$ is contracted with the factor matrix $\boldsymbol{V}\in\mathbb{R}^{d\times R_v}$ along the shared mode of size $d$, producing the intermediate tensor $\mathcal{H}\in\mathbb{R}^{N\times R_v\times (T-d)}$. Second, the core tensor $\mathcal{G}$ is contracted with $\mathcal{H}$ along their shared mode of size $R_v$ to produce the auxiliary tensor $\mathcal{L}\in\mathbb{R}^{R_w\times N\times R_u\times (T-d)}$. These two steps give an auxiliary tensor $\mathcal{L}$ outside the loop of the CG-based IRLS and simplify the computation of $\mathcal{P}(\boldsymbol{U};\{\boldsymbol{\vartheta}\}_t)$. Third, $\mathcal{L}$ is contracted twice with the weighted Gram tensor $\{\boldsymbol{W}^\top\operatorname{diag}(\boldsymbol{\vartheta}_{t}^{(\kappa)})\boldsymbol{W}\}_t\in\mathbb{R}^{R_w\times R_w\times (T-d)}$ and the decision matrix $\boldsymbol{U}$ to match the final dimension $N\times R_u$. Note that the weighted Gram tensor can be computed in advance outside the iterative process of CG. Each contraction in this pipeline is implemented as an Einstein summation over the relevant shared index, so that the overall computation scales with the size of the individual factor tensors rather than with the size of the full Kronecker-product matrix (see Lemma~\ref{complexity_einsum_lemma} for details), which is essential for keeping the CG-based IRLS solver tractable at the high-dimensional scales.

\begin{lemma}
[Kronecker-free computational complexity]\label{complexity_einsum_lemma}
Evaluating the multi-linear operator \(P(\boldsymbol{U};\{\boldsymbol{\vartheta}_t^{(\kappa)}\}_t)\) using the Einstein-summation pipeline in Figure~\ref{multi_graph_U} requires
\begin{equation}
\mathcal{O}\left(
(T-d)N
\left(
dR_v+R_uR_vR_w+R_uR_w^2
\right)
\right)
\end{equation}
floating-point operations (FLOPs). The intermediate tensors \(\mathcal{H}\) and \(\mathcal{L}\) have sizes \(N\times R_v\times(T-d)\) and \(R_w\times N\times R_u\times(T-d)\), respectively, therefore storing them explicitly requires
\begin{equation}
\mathcal{O}\left((T-d)(NR_v+NR_uR_w)\right)
\end{equation}
memory, in addition to the \(\mathcal{O}((T-d)R_w^2)\) storage required if all weighted Gram matrices are retained. With streaming over \(t\), the intermediate memory can be reduced to
\begin{equation}
\mathcal{O}(NR_v+NR_uR_w+R_w^2).
\end{equation}

In contrast, explicitly constructing the Kronecker-product design matrix \(\boldsymbol{V}\otimes \boldsymbol{U}\in\mathbb{R}^{Nd\times R_uR_v}\) requires \(\mathcal{O}(NdR_uR_v)\) memory, while explicitly forming its associated Gram matrix can incur quadratic dependence on \(Nd\). Thus, the proposed Einstein-summation implementation avoids explicitly constructing the large Kronecker-product design matrix and substantially reduces the computational and memory costs of the CG solver.

\end{lemma}

\subsubsection{$\boldsymbol{V}$-Subproblem}

Minimizing the weighted least squares with respect to $\boldsymbol{V}\in\mathbb{R}^{d\times R_v}$ is converted into finding $\nabla_{\boldsymbol{V}}\mathcal{E}^{(\kappa)}=\boldsymbol{0}$. In particular, we utilize the property of Kronecker product in Lemma~\ref{kron_derivative_lemma} to obtain the first-order derivative of the objective $\mathcal{E}^{(\kappa)}$. Thus, we have
\begin{equation}\label{sylvester_eq_V}
\sum_{t}\boldsymbol{X}_t^\top\boldsymbol{U}\mathcal{M}_{R_u\times R_v}(\boldsymbol{\xi}_t)=\sum_{t}\boldsymbol{X}_t^\top\boldsymbol{U}\mathcal{M}_{R_u\times R_v}(\boldsymbol{\xi}_t^{\star}),
\end{equation}
where both $\boldsymbol{\xi}_t$ and $\boldsymbol{\xi}_t^\star$ are defined in Eq.~\eqref{xi_def}. We solve this generalized Sylvester equation by the CG-based IRLS, in which the Einstein summation is used to accelerate computations of the multi-linear combination, i.e., the left-hand side of Eq.~\eqref{sylvester_eq_V}, denoted by $\mathcal{P}(\boldsymbol{V};\{\boldsymbol{\vartheta}_{t}^{(\kappa)}\}_{t})$.

\begin{figure*}[h!]
\centering
\includegraphics[width=0.85\textwidth]{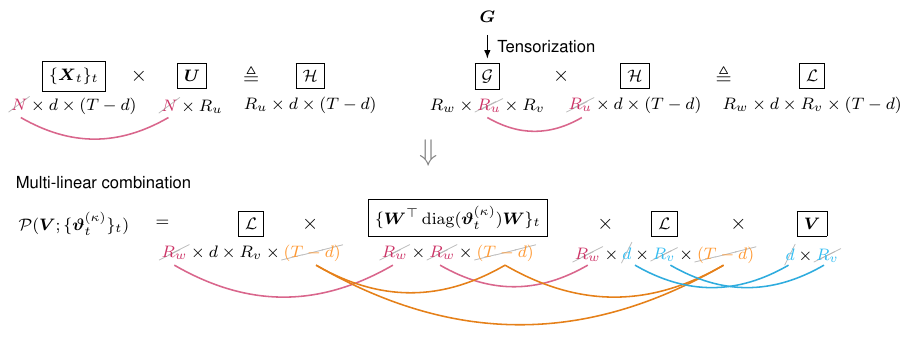}
\caption{Illustration of computing the left-hand side of the generalized Sylvester equation with respect to the decision matrix $\boldsymbol{V}$. To facilitate computations, the auxiliary tensors include $\mathcal{H}\in\mathbb{R}^{R_u\times d\times (T-d)}$ and $\mathcal{L}\in\mathbb{R}^{R_w\times d\times R_v\times (T-d)}$.}
\label{multi_graph_V}
\end{figure*}

Figure~\ref{multi_graph_V} shows an efficient computation of the multi-linear combination $\mathcal{P}(\boldsymbol{V};\{\boldsymbol{\vartheta}_{t}^{(\kappa)}\}_{t})$ for the $\boldsymbol{V}$-subproblem. First, the lagged observation tensor $\{\boldsymbol{X}_t\}_t\in\mathbb{R}^{N\times d\times (T-d)}$ is contracted with the factor matrix $\boldsymbol{U}\in\mathbb{R}^{N\times R_u}$ along the shared mode of size $N$, producing the intermediate tensor $\mathcal{H}\in\mathbb{R}^{R_u\times d\times (T-d)}$. Second, the core tensor $\mathcal{G}$ is contracted with $\mathcal{H}$ along their shared mode of size $R_u$ to produce the auxiliary tensor $\mathcal{L}\in\mathbb{R}^{R_w\times d\times R_v\times (T-d)}$. Third, $\mathcal{L}$ is contracted twice with the weighted Gram matrix and the decision matrix $\boldsymbol{V}$ to match the final dimension $d\times R_v$.

\subsection{Algorithmic Implementation}

When using the alternating minimization for nonconvex optimization, an appropriate initialization strategy is important for the convergence of robust tensor autoregression. In this work, we initialize the intercept vector by $\boldsymbol{\mu}=\boldsymbol{0}$. The initial factor matrix $\boldsymbol{W}\in\mathbb{R}^{N\times R_w}$ is selected from the first $R_w$ left singular vectors of $\{\boldsymbol{y}_t\}_t$ via the use of randomized singular value decomposition (SVD) \cite{brunton2022data}. The same initialization strategy is applied to the factor matrices $\boldsymbol{U}\in\mathbb{R}^{N\times R_u}$ and $\boldsymbol{V}\in\mathbb{R}^{d\times R_v}$ by leveraging $\{\boldsymbol{x}_t\}_t$. As these factor matrices are available, then the core tensor $\mathcal{G}\in\mathbb{R}^{R_w\times R_u\times R_v}$ is initialized by the least squares:
\begin{equation}\label{init_G}
\boldsymbol{G}:=\arg\min_{\boldsymbol{G}}\,\frac{1}{2}\sum_{t}\bigl\|\boldsymbol{y}_t-\boldsymbol{W}\boldsymbol{G}\operatorname{vec}(\boldsymbol{U}^\top\boldsymbol{X}_t\boldsymbol{V})\bigr\|_2^2.
\end{equation}

We solve the nonconvex optimization of robust tensor autoregression by iteratively updating each component, see Algorithm~\ref{HTAR_algo}. The subproblems with nonconvex objective functions can be solved by IRLS methods. In particular, the decision variables $\boldsymbol{G}$, $\boldsymbol{U}$, and $\boldsymbol{V}$ are not separable, the subproblems are converted into solving generalized Sylvester equations with CG. To maintain scalability, we leverage Einstein summation for computing $\boldsymbol{U}$ and $\boldsymbol{V}$, avoiding explicit construction of massive Kronecker products.

\begin{algorithm}[h!]
\caption{Robust Tensor Autoregression}
\label{HTAR_algo}
\begin{algorithmic}[1]
\STATE \textbf{Input:} Time series $\boldsymbol{y}_t \in \mathbb{R}^{N}, t \in [T]$; order $d\in\mathbb{Z}^{+}$; multi-linear rank $(R_w,R_u,R_v)$; loss parameters $p\in[0,1]$, $\delta>0$; tolerances $\epsilon_{\rm CG},\epsilon_{F}$ and iteration limits $K_{\max},\ell_{\max},\Gamma_{\max}$. 
\STATE \textbf{Initialization:} Let $\boldsymbol{\mu}=\boldsymbol{0}$, initialize the factor matrices $\boldsymbol{W},\boldsymbol{U},\boldsymbol{V}$ with randomized SVD, and initialize $\boldsymbol{G}$ by the least squares in Eq.~\eqref{init_G}. 
\STATE Set $\gamma=0$.
\WHILE{$\gamma<\Gamma_{\max}$ and $\big(\mathcal{F}(\boldsymbol{\theta}^{(\gamma-1)})-\mathcal{F}(\boldsymbol{\theta}^{(\gamma)})\big)>\epsilon_{F}\,\mathcal{F}(\boldsymbol{\theta}^{(\gamma-1)})$ (checked for $\gamma\ge1$)} 
\FOR{$\kappa=1,\dots,K_{\max}$} 
\STATE Compute the weights $\vartheta_{n,t}$ by Eq.~\eqref{update_vartheta} from the current residuals $\varepsilon_{n,t}$, and update $\boldsymbol{\mu}\in\mathbb{R}^{N}$ by Eq.~\eqref{solution_to_mu}. 
\ENDFOR 
\FOR{$n \in [N]$}
\FOR{$\kappa=1,\dots,K_{\max}$} 
\STATE Compute $\vartheta_{n,t}$ by Eq.~\eqref{update_vartheta} from the current residuals, and update $\boldsymbol{w}_n\in\mathbb{R}^{R_w}$ by Eq.~\eqref{solution_to_W}. 
\ENDFOR 
\ENDFOR
\STATE Update $\boldsymbol{G}\in\mathbb{R}^{R_w\times (R_uR_v)}$ by the CG-based IRLS in Algorithm~\ref{cg_irls_algo} with $\boldsymbol{\Phi}_{\rm cur}=\boldsymbol{G}$. 
\STATE Update $\boldsymbol{U}\in\mathbb{R}^{N\times R_u}$ by the CG-based IRLS in Algorithm~\ref{cg_irls_algo} with $\boldsymbol{\Phi}_{\rm cur}=\boldsymbol{U}$. 
\STATE Update $\boldsymbol{V}\in\mathbb{R}^{d\times R_v}$ by the CG-based IRLS in Algorithm~\ref{cg_irls_algo} with $\boldsymbol{\Phi}_{\rm cur}=\boldsymbol{V}$. 
\STATE Update $\gamma:=\gamma+1$.
\ENDWHILE
\STATE \textbf{Return:} Decision variables $\{\boldsymbol{\mu},\boldsymbol{W},\boldsymbol{G},\boldsymbol{U},\boldsymbol{V}\}$.
\end{algorithmic}
\end{algorithm}


\subsection{Convergence Analysis}\label{sec:convergence}

In this subsection, we analyze the alternating minimization scheme with iteratively reweighted least squares (AM-IRLS) in Algorithm~\ref{HTAR_algo} applied to the {unregularized} objective $\mathcal{F}$ in Eq.~\eqref{obj_F}. We show that every IRLS block update decreases $\mathcal{F}$ by a quantity controlled by the block gradient, that $\|\nabla \mathcal{F}\|^2$ is summable along the cycle-start iterates (which gives an $\mathcal{O}(1/\Gamma)$ rate for the best iterate), and that every limit point is a stationary point of $\mathcal{F}$. We do not claim convergence of the whole sequence, nor any global optimality. Because the Tucker parameterization has scaling indeterminacy (Remark~\ref{rem:sym}), compactness of sublevel sets is unavailable and we instead state two explicit assumptions on the iterates.


Algorithm~\ref{HTAR_algo} updates the blocks cyclically in the order $\boldsymbol{\mu}\to \boldsymbol{W}\to \boldsymbol{G}\to \boldsymbol{U}\to \boldsymbol{V}$; we index the five blocks by $j=1,\dots,5$.
Let $\boldsymbol\theta^{(\gamma)}$ be the iterate at the beginning of cycle $\gamma$, and $\boldsymbol\theta^{(\gamma,j)}$ the iterate just before the $j$-th block is updated, so $\boldsymbol\theta^{(\gamma,1)}=\boldsymbol\theta^{(\gamma)}$ and $\boldsymbol\theta^{(\gamma,6)}=\boldsymbol\theta^{(\gamma+1)}$.
Each block $Z\in\{\boldsymbol\mu,\boldsymbol W,\boldsymbol G,\boldsymbol U,\boldsymbol V\}$ is a vector
($\boldsymbol\mu$) or a matrix ($\boldsymbol W,\boldsymbol G,\boldsymbol U,\boldsymbol V$). In the analysis
we identify $Z$ with its vectorization $\mathrm{vec}(Z)$, so that inner products, gradients and
Hessians act on vectors. Algorithm~\ref{cg_irls_algo}
operates on $\boldsymbol\phi=\mathrm{vec}(\boldsymbol\Phi)$, i.e., $\boldsymbol\Phi=Z$ in matrix form.
Here, $\boldsymbol G\in\mathbb R^{R_w\times(R_uR_v)}$ is the mode-1 unfolding of the core tensor $\mathcal G$.

A \emph{block update} of a block $Z$ is one IRLS (majorization--minimization) step with a fixed parameter $\tau\ge0$ ($\tau=0$ is the plain algorithm):
(a) recompute the weights $\vartheta_{n,t}=\vartheta(\varepsilon_{n,t})$ from the residuals at the current iterate;
(b) with all other blocks fixed, form the surrogate 
\begin{equation}
\tilde G_Z(Z):=G_Z(Z)+\frac{\tau}{2}\|Z-Z_{\rm old}\|_2^2,
\end{equation}
where
\begin{equation}
G_Z(Z):=\sum_{n,t}\Big[\rho_{\delta,p}(\varepsilon^{\rm old}_{n,t})+\tfrac{\vartheta^{\rm old}_{n,t}}{2}\big(\varepsilon_{n,t}(Z)^2-(\varepsilon^{\rm old}_{n,t})^2\big)\Big],
\end{equation}
and minimize it either exactly within $Z_{\rm old}+\mathrm{range}(\tilde{H}_{Z})$, or by $k\ge1$ CG iterations \emph{warm-started} at $Z_{\rm old}$ (Algorithm~\ref{cg_irls_algo} with $\boldsymbol{\Phi}_0=Z_{\rm old}$, $\boldsymbol{q}_0=\boldsymbol{r}_0$); the last CG iterate is the accepted new value $Z_{\rm new}$.
In Algorithm~\ref{HTAR_algo}, the $\boldsymbol{\mu}$- and $\boldsymbol{W}$-blocks are solved exactly by Eqs.~\eqref{solution_to_mu} and~\eqref{solution_to_W}, and the $\boldsymbol{G}$-, $\boldsymbol{U}$-, $\boldsymbol{V}$-blocks by Algorithm~\ref{cg_irls_algo}.
No regularization term is added to $\mathcal{F}$. We write $\tilde H_Z:=H_Z+\tau \boldsymbol{I}\succeq0$ for the Hessian of $\tilde G_Z$, where $H_Z$ is the Hessian of $G_Z$.
For the theoretical analysis, CG is considered in exact arithmetic; numerical roundoff is not part of the stated descent argument.

\begin{assumption}[Bounded iterates]\label{ass:bdd}
All accepted iterates, i.e., the iterates $\boldsymbol\theta^{(\gamma,j)}$ obtained after each block update (including the cycle-start iterates $\boldsymbol\theta^{(\gamma)}$), lie in a compact set $\mathcal K$.
The inner CG iterates that are not accepted need not lie in $\mathcal K$.
\end{assumption}

\begin{assumption}[Uniform curvature]\label{ass:curv}
There exists $m>0$ such that, for every block update along the sequence,
\begin{equation}
\|\boldsymbol{v}\|_{\tilde{H}_Z}^2\triangleq\boldsymbol{v}^\top\tilde H_Z\boldsymbol{v}\ \ge\ m\|\boldsymbol{v}\|_2^2,\qquad\forall\,\boldsymbol{v}\in\mathrm{range}(\tilde H_Z).
\end{equation}
This excludes arbitrarily small positive curvature of the weighted block design; it does not require $\tilde H_Z$ to be full rank. If $\tau>0$, the condition holds automatically with $m=\tau$.
\end{assumption}

\begin{theorem}[Stationarity of limit points of AM-IRLS]\label{thm:conv}
Let $\rho_{\delta,p}$ be the robust loss with $p\in[0,1]$, $\delta>0$, let $T-d\ge1$, and suppose Assumptions~\ref{ass:bdd} and~\ref{ass:curv} hold.
Then there are constants $L,m,\ell_{\star}>0$ such that:
\begin{enumerate}
\item[(I)] (sufficient decrease) for every block update of a block $Z$ (vectorized),
$\mathcal{F}(\boldsymbol\theta_{\rm new})\le \mathcal{F}(\boldsymbol\theta_{\rm old})-\frac{1}{2L}\|\nabla_Z\mathcal{F}(\boldsymbol\theta_{\rm old})\|_2^2$;
\item[(II)] (small steps) $\|Z_{\rm new}-Z_{\rm old}\|_2^2\le\frac{2}{m}\big(\mathcal{F}(\boldsymbol\theta_{\rm old})-\mathcal{F}(\boldsymbol\theta_{\rm new})\big)$;
\item[(III)] $\{\mathcal{F}(\boldsymbol\theta^{(\gamma)})\}$ is non-increasing and converges to a finite limit $\mathcal{F}^\ast\ge0$;
\item[(IV)] (rate) with $C:=4L+20\ell_{\star}^2/m$,
\begin{equation}
\begin{aligned}
\sum_{\gamma=0}^{\infty}\|\nabla \mathcal{F}(\boldsymbol\theta^{(\gamma)})\|_2^2&\le C\big(\mathcal{F}(\boldsymbol\theta^{(0)})-\mathcal{F}^\ast\big), \\
\min_{0\le\gamma<\Gamma}\|\nabla \mathcal{F}(\boldsymbol\theta^{(\gamma)})\|_2^2&\le\frac{C\,(\mathcal{F}(\boldsymbol\theta^{(0)})-\mathcal{F}^\ast)}{\Gamma}; \\
\end{aligned}
\end{equation}
\item[(V)] $\{\boldsymbol\theta^{(\gamma)}\}$ has at least one limit point, and every limit point $\boldsymbol\theta^\ast$ satisfies $\nabla \mathcal{F}(\boldsymbol\theta^\ast)=\boldsymbol0$.
\end{enumerate}
\end{theorem}

\begin{proof}
\textbf{Step 1: structure of a block update.}
Fix a block $Z$ (vectorized). Because the other blocks are fixed, each residual is affine in $Z$: $\varepsilon_{n,t}(Z)=c_{n,t}-\boldsymbol{a}_{n,t}^\top Z$, where the coefficients $\boldsymbol{a}_{n,t}$ are polynomials in the other blocks and the data. Stack the $\boldsymbol{a}_{n,t}^\top$ into $A_Z$ and let $\boldsymbol{D}=\mathrm{diag}(\{{\vartheta}^{\rm old}_{n,t}\}_{n,t})$. By Lemma~\ref{lem:concave}, $0\prec \boldsymbol{D}\preceq \boldsymbol{I}$, and $H_Z=A_Z^\top \boldsymbol{D}A_Z$.
The other blocks are part of an accepted iterate, so by Assumption~\ref{ass:bdd} $\|A_Z\|_2$ is bounded on $\mathcal K$, and
\begin{equation}
\tilde H_Z\preceq L\boldsymbol{I},\qquad L:=\max_Z\sup_{\mathcal K}\|A_Z\|_2^2+\tau<\infty.
\end{equation}

\textbf{Step 2: majorization and gradient matching.}
By Lemma~\ref{cor:major} applied to every residual, $\mathcal{F}(\boldsymbol\theta\text{ with block }Z)\le G_Z(Z)\le\tilde G_Z(Z)$ for \emph{all} $Z$, with equality $\mathcal{F}(\boldsymbol\theta_{\rm old})=G_Z(Z_{\rm old})=\tilde G_Z(Z_{\rm old})$.
Both sides are $C^1$ and touch at $Z_{\rm old}$ (the proximal term has zero value and zero gradient there), hence
\begin{equation}
\boldsymbol{g}:=\nabla\tilde G_Z(Z_{\rm old})=\nabla_Z\mathcal{F}(\boldsymbol\theta_{\rm old}).
\end{equation}
Moreover $\boldsymbol{g}=-A_Z^\top \boldsymbol{D}\boldsymbol{r}$ for the residual vector $\boldsymbol{r}=({\varepsilon}^{\rm old}_{n,t})$, and $\mathrm{range}(A_Z^\top \boldsymbol{D})=\mathrm{range}(A_Z^\top)=\mathrm{range}(H_Z)\subseteq\mathrm{range}(\tilde H_Z)$ because $\boldsymbol{D}\succ0$; hence $\boldsymbol{g}\in\mathrm{range}(\tilde H_Z)$ and the normal equations of $\tilde G_Z$ are consistent.

\textbf{Step 3: facts on warm-started CG (exact arithmetic).}
Let $Z_0=Z_{\rm old}$ and let $Z_k\in Z_0+\mathcal K_k$, $\mathcal K_k:=\mathrm{span}\{\boldsymbol{g},\tilde H_Z\boldsymbol{g},\dots,\tilde H_Z^{k-1}\boldsymbol{g}\}\subseteq\mathrm{range}(\tilde H_Z)$, be the CG iterates; $Z_k$ minimizes $\tilde G_Z$ over $Z_0+\mathcal K_k$. Let $Z^\star:=Z_0-\tilde H_Z^{\dagger}\boldsymbol{g}$ be the exact block update (the limit of CG), so that $\boldsymbol{g}=\tilde H_Z(Z_0-Z^\star)$ and $\tilde G_Z(z)=\frac12\|z-Z^\star\|^2_{\tilde H_Z}+\mathrm{const}$. Then:
\begin{itemize}
\item[(a)] $\tilde G_Z(Z_k)$ is non-increasing in $k$, since $\mathcal K_k\subseteq\mathcal K_{k+1}$.
\item[(b)] Optimality of $Z_k$ over $Z_0+\mathcal K_k$ gives $\langle Z_k-Z^\star,\,Z_k-Z_0\rangle_{\tilde H_Z}=0$, hence
$\|Z_0-Z^\star\|^2_{\tilde H_Z}=\|Z_k-Z_0\|^2_{\tilde H_Z}+\|Z_k-Z^\star\|^2_{\tilde H_Z}$ and therefore
\begin{equation}
\tilde G_Z(Z_0)-\tilde G_Z(Z_k)=\tfrac12\|Z_k-Z_0\|^2_{\tilde H_Z}.
\end{equation}
\item[(c)] $Z_1$ is the exact line-search steepest-descent step, so for $\boldsymbol{g}\ne\boldsymbol{0}$ and every $k\ge1$ (including $k=\infty$),
\begin{equation}
\begin{aligned}
\tilde G_Z(Z_0)-\tilde G_Z(Z_k)\ \ge\ & \tilde G_Z(Z_0)-\tilde G_Z(Z_1) \\
=&\frac{\|\boldsymbol{g}\|_2^4}{2\,\boldsymbol{g}^\top\tilde H_Z\boldsymbol{g}}\ \ge\ \frac{\|\boldsymbol{g}\|_2^2}{2L}.
\end{aligned}
\end{equation}
\end{itemize}
If $\boldsymbol{g}=\boldsymbol{0}$ then $Z_{\rm new}=Z_{\rm old}$ and (I)--(II) hold trivially.

\textbf{Step 4: proof of (I) and (II).}
Let $Z_{\rm new}=Z_k$, $k\ge1$. By Step~2 and Step~3(c),
\begin{equation}
\begin{aligned}
\mathcal{F}(\boldsymbol\theta_{\rm new})\le\tilde G_Z(Z_{\rm new})\le&\tilde G_Z(Z_{\rm old})-\frac{\|\boldsymbol{g}\|_2^2}{2L} \\
=&\mathcal{F}(\boldsymbol\theta_{\rm old})-\frac{1}{2L}\|\nabla_Z\mathcal{F}(\boldsymbol\theta_{\rm old})\|_2^2,
\end{aligned}
\end{equation}
which is (I).
For (II), $Z_{\rm new}-Z_{\rm old}\in\mathrm{range}(\tilde H_Z)$, so Assumption~\ref{ass:curv} gives $\|Z_{\rm new}-Z_{\rm old}\|^2_{\tilde H_Z}\ge m\|Z_{\rm new}-Z_{\rm old}\|_2^2$. Using Step~3(b) and $\tilde G_Z(Z_{\rm new})\ge \mathcal{F}(\boldsymbol\theta_{\rm new})$,
\begin{equation}
\begin{aligned}
\|Z_{\rm new}-Z_{\rm old}\|_2^2\le&\tfrac1m\|Z_{\rm new}-Z_{\rm old}\|^2_{\tilde H_Z} \\
=&\tfrac2m\big(\tilde G_Z(Z_{\rm old})-\tilde G_Z(Z_{\rm new})\big) \\
\le&\tfrac2m\big(\mathcal{F}(\boldsymbol\theta_{\rm old})-\mathcal{F}(\boldsymbol\theta_{\rm new})\big).
\end{aligned}
\end{equation}

\textbf{Step 5: proof of (III).}
By (I), $\mathcal{F}$ is non-increasing along all block updates, and $\mathcal{F}\ge0$; hence $\mathcal{F}(\boldsymbol\theta^{(\gamma)})\downarrow \mathcal{F}^\ast\ge0$.

\textbf{Step 6: Lipschitz continuity of $\nabla \mathcal{F}$.}
Write $\mathcal{F}(\boldsymbol\theta)=\sum_{n,t}\rho_{\delta,p}(\varepsilon_{n,t}(\boldsymbol\theta))$, where $\varepsilon_{n,t}$ is a polynomial in $\boldsymbol\theta$. Then $\nabla \mathcal{F}=\sum_{n,t}\rho'_{\delta,p}(\varepsilon_{n,t})\nabla\varepsilon_{n,t}$. On the compact convex set $\bar{\mathcal K}:=\mathrm{conv}(\mathcal K)$, $\varepsilon_{n,t}$ and $\nabla\varepsilon_{n,t}$ are bounded and Lipschitz; $\rho'_{\delta,p}$ is bounded by $\delta$ and $1$-Lipschitz (Lemma~\ref{lem:concave}). Products of bounded Lipschitz functions are Lipschitz, so $\nabla \mathcal{F}$ is Lipschitz on $\bar{\mathcal K}$ with some constant $\ell_{\star}<\infty$. Note that $L$ in Step 1 bounds the Hessian $\tilde{H}_Z$, while $\ell_{\star}$ bounds the Lipschitz constant of $\nabla\mathcal{F}$. They are distinct quantities and should not be confused.

\textbf{Step 7: proof of (IV).}
Fix a cycle $\gamma$. Let $s_j:=\|Z_{j,\rm new}-Z_{j,\rm old}\|_2$ be the step of the $j$-th block, $\Delta_j:=\mathcal{F}(\boldsymbol\theta^{(\gamma,j)})-\mathcal{F}(\boldsymbol\theta^{(\gamma,j+1)})\ge0$ and $\Delta_\gamma:=\sum_j\Delta_j=\mathcal{F}(\boldsymbol\theta^{(\gamma)})-\mathcal{F}(\boldsymbol\theta^{(\gamma+1)})$.
By (I), $\|\nabla_{Z_j}\mathcal{F}(\boldsymbol\theta^{(\gamma,j)})\|_2^2\le2L\Delta_j$; by (II), $s_j^2\le\frac2m\Delta_j$.
Since the blocks are disjoint coordinates of $\boldsymbol\theta$, $\|\boldsymbol\theta^{(\gamma,j)}-\boldsymbol\theta^{(\gamma)}\|_2^2=\sum_{i<j}s_i^2\le\frac2m\Delta_\gamma$.
By Step~6 (all these points lie in $\mathcal K\subseteq\bar{\mathcal K}$),
\[
\|\nabla_{Z_j}\mathcal{F}(\boldsymbol\theta^{(\gamma)})\|_2^2\le2\|\nabla_{Z_j}\mathcal{F}(\boldsymbol\theta^{(\gamma,j)})\|_2^2+2\ell_{\star}^2\|\boldsymbol\theta^{(\gamma,j)}-\boldsymbol\theta^{(\gamma)}\|_2^2.
\]
Summing over $j=1,\dots,5$,
\[
\|\nabla \mathcal{F}(\boldsymbol\theta^{(\gamma)})\|_2^2\le4L\Delta_\gamma+10\ell_{\star}^2\cdot\tfrac2m\Delta_\gamma=\Big(4L+\tfrac{20\ell_{\star}^2}{m}\Big)\Delta_\gamma=C\Delta_\gamma.
\]
Summing over $\gamma$ and telescoping gives the first claim in (IV); the second follows because the minimum is at most the average.

\textbf{Step 8: proof of (V).}
By Assumption~\ref{ass:bdd}, $\{\boldsymbol\theta^{(\gamma)}\}\subset\mathcal K$ has a convergent subsequence $\boldsymbol\theta^{(\gamma_k)}\to\boldsymbol\theta^\ast$. By (IV), $\|\nabla \mathcal{F}(\boldsymbol\theta^{(\gamma)})\|_2\to0$. Since $\mathcal{F}\in C^1$, $\nabla \mathcal{F}(\boldsymbol\theta^\ast)=\lim_k\nabla \mathcal{F}(\boldsymbol\theta^{(\gamma_k)})=\boldsymbol0$.
\end{proof}

\begin{remark}[Tucker symmetry and noncompact sublevel sets]\label{rem:sym}
The map $(\boldsymbol{W},\mathcal{G},\boldsymbol{U},\boldsymbol{V})\mapsto(c\boldsymbol{W},\,c^{-1} \mathcal{G},\,\boldsymbol{U},\,\boldsymbol{V})$, $c>0$, leaves $\mathcal A=\mathcal G\times_1\boldsymbol{W}\times_2\boldsymbol{U}\times_3\boldsymbol{V}$ and hence $\mathcal{F}$ unchanged (more generally, $\boldsymbol{W}\mapsto \boldsymbol{W}\boldsymbol{P}$, $\mathcal G\mapsto\mathcal G\times_1\boldsymbol{P}^{-1}$ for invertible $\boldsymbol{P}$, and similarly for $\boldsymbol{U},\boldsymbol{V}$).
Consequently, every nonempty sublevel set of $\mathcal{F}$ is unbounded. Indeed, let $\boldsymbol\theta$ belong to it. If one of $\boldsymbol{W},\mathcal G,\boldsymbol{U},\boldsymbol{V}$ is zero, then $\mathcal A=0$ and the remaining factors (which have positive dimension) can be changed arbitrarily without changing $\mathcal{F}$. If all four are nonzero, then $\|c\boldsymbol{W}\|_F\to\infty$ as $c\to\infty$ along the orbit above.
This is why boundedness is imposed on the iterates (Assumption~\ref{ass:bdd}) rather than on a sublevel set.
\end{remark}

\begin{remark}[On the assumptions and extensions]\label{rem:assump}
(1) For the $\mu$-block, $\tilde H_\mu$ is diagonal with entries $\tau+\sum_t\vartheta_{n,t}\ge(T-d)\vartheta_{\min}$, where $\vartheta_{\min}:=\min\{1,(\delta/R)^{2-p}\}>0$ and $R:=\sup_{\mathcal K}\max_{n,t}|\varepsilon_{n,t}|<\infty$; hence Assumption~\ref{ass:curv} holds automatically for $\mu$ (this uses $T-d\ge1$). For $\boldsymbol{W},\mathcal G,\boldsymbol{U},\boldsymbol{V}$ it is a non-degeneracy condition on the weighted block design.
(2) With $\tau>0$ the surrogate is strongly convex, Assumption~\ref{ass:curv} is automatic ($m=\tau$) and CG is applied to a positive definite system. The proximal term does \emph{not} prevent scale drift between $\mathcal G$ and $(\boldsymbol{W},\boldsymbol{U},\boldsymbol{V})$, so Assumption~\ref{ass:bdd} is still required.
(3) If $\tilde H_Z$ is singular and a block is solved exactly, $Z_{\rm new}$ must be the minimizer closest to $Z_{\rm old}$, i.e., $Z_{\rm old}-\tilde H_Z^{\dagger}\boldsymbol{g}$ (not an arbitrary minimizer, e.g., one with a null-space component), so that $Z_{\rm new}-Z_{\rm old}\in\mathrm{range}(\tilde H_Z)$ as used in Step~4.
(4) If several IRLS iterations (each with freshly recomputed weights) are run per block, treat each as a separate block update. Then (I)--(III) and (V) hold unchanged, and (IV) holds with $C=4L+20K\ell_{\star}^2/m$, where $K$ is the maximal number of IRLS iterations per block, because repeated steps of the same block are bounded by Cauchy--Schwarz, $(\sum_is_i)^2\le K\sum_is_i^2$.
(5) Assumption~\ref{ass:bdd} cannot be verified a priori. In practice we monitor $\mathcal{F}(\boldsymbol\theta^{(\gamma)})$, the factor norms $\|\boldsymbol{W}\|_F,\|\mathcal G\|_F,\|\boldsymbol{U}\|_F,\|\boldsymbol{V}\|_F$, and $\|\nabla \mathcal{F}(\boldsymbol\theta^{(\gamma)})\|_2$ along the iterations.
(6) We do not claim convergence of the whole sequence to a single stationary point, nor any optimality guarantee; the statement concerns stationarity of limit points and the rate in (IV).
\end{remark}

\section{Experiments}\label{experiments}

In this section, we conduct extensive prediction experiments on real-world time series data, including Wikipedia page view time series \cite{wikimedia_pageviews_dataset} and station-level climate variable time series (e.g., daily maximum temperature) collected in North America \cite{thornton2022daymet}. To highlight the importance of robustness in the autoregression model, we consider heavy-tailed time series prediction scenarios with additive synthetic Student-$t$ noises. For the high-dimensional time series, we examine the prediction performance of robust tensor autoregression with both $\ell_2$-norm and robust loss functions.

\subsection{Examining Robust Loss Functions}\label{exp:univariate}

Autoregressive models fitted under the standard $\ell_2$-norm loss are known to be sensitive to heavy-tailed noise and data irregularities. Robust autoregression under the Huber loss mitigates this by transitioning to a linear penalty for residuals exceeding the threshold $\delta$, effectively bounding the influence function of each observation and down-weighting outliers without discarding them.

Consider a univariate time series of hourly Wikipedia page views $\boldsymbol{y}=\{y_t\}_{t\in[T]}\in\mathbb{R}^{T}$ collected from \cite{wikimedia_pageviews_dataset}, an order-$d$ autoregressive model expresses each observation as a linear combination of its $d$ most recent lags, with residual at time $t$ defined as:
\begin{equation}
\varepsilon_{t}=y_t-\sum_{k=1}^{d}a_{k}y_{t-k},
\end{equation}
where $\boldsymbol{a}=\{a_k\}_{k\in[d]}\in\mathbb{R}^{d}$ is the coefficient vector. Fitting $\boldsymbol{a}$ with $\ell_2$-norm loss function $f(\varepsilon_{t})=\varepsilon_t^2/2$ yields a standard autoregression; replacing this with Huber loss function $\rho_{\delta}(\varepsilon_t)$ (see Definition~\ref{huber_loss_def}) yields Huber autoregression. The optimization problems over these coefficients $a_k,k\in[d]$ with $f(\varepsilon_t)$ and $\rho_{\delta}(\varepsilon_t)$ are referred to as $\ell_2$-norm autoregression and Huber autoregression, respectively.

\begin{figure}[h!]
\centering
\includegraphics[width=0.5\textwidth]{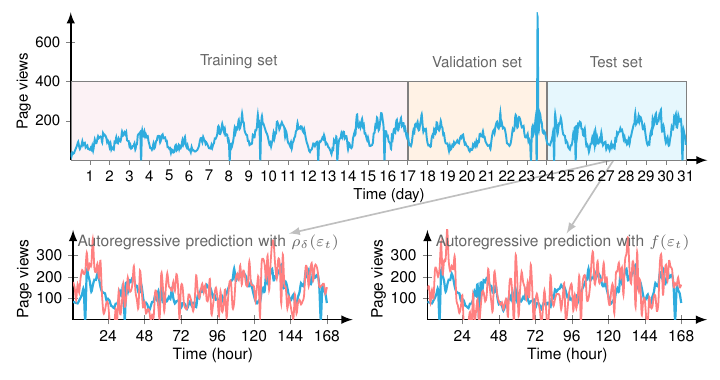}
\caption{Hourly page view time series of the Wikipedia article \texttt{Machine\_learning} across January 2024. On the test set, we visualize the predicted page views of both Huber autoregression with $\rho_{\delta}(\varepsilon_t)$ (left panel) and $\ell_2$-norm induced autoregression with $f(\varepsilon_t)$ (right panel).}
\label{ml_example}
\end{figure}

To empirically validate the robustness advantage of Huber autoregression, we use hourly page view counts for the Wikipedia article \texttt{Machine\_learning}\footnote{The time series represents how many times the Wikipedia page \url{https://en.wikipedia.org/wiki/Machine_learning} has been viewed at each hour.} throughout January 2024, see Figure~\ref{ml_example}. As can be seen, the time series exhibits both impulsive outliers and missing observations, representative of real-world web traffic data. The dataset is partitioned into a 17-day training set, a 7-day validation set (used exclusively for tuning threshold $\delta$), and 7-day test set, targeting a {12-hour-ahead} forecasting horizon. For each rolling prediction step, we only keep the 12-hour predictions as our results. The performance metric of time series prediction includes the mean absolute error (MAE) and the root mean square error (RMSE), which are defined as follows,
\begin{equation*}
\operatorname{MAE}=\frac{1}{n}\sum_{i=1}^{n}{|y_i-\hat{y}_i|},\quad
\operatorname{RMSE}=\sqrt{\frac{1}{n}\sum_{i=1}^{n}(y_i-\hat{y}_i)^2},
\end{equation*}
where $n$ is the total number of predicted values, and $y_i$ and $\hat{y}_i$ are the actual value and its prediction, respectively.

For the page view time series of \texttt{Machine\_learning} in Figure~\ref{ml_example}, the Huber threshold is selected by grid search over integers $\delta\in[1,50]$ on the validation set, with $\delta=20$ minimizing held-out RMSE. The relatively large optimal $\delta$ is consistent with the series' characteristics: the residual scale is moderate, a high threshold is therefore needed before the linear tail activates. On the test set, Huber autoregression achieves $\operatorname{MAE}=57.92$ and $\operatorname{RMSE}=73.45$, versus $\operatorname{MAE}=64.68$ and $\operatorname{RMSE}=81.73$ for $\ell_2$-norm autoregression. The consistent improvement across both metrics is significant.

\begin{figure}[h!]
\centering
\includegraphics[width=0.5\textwidth]{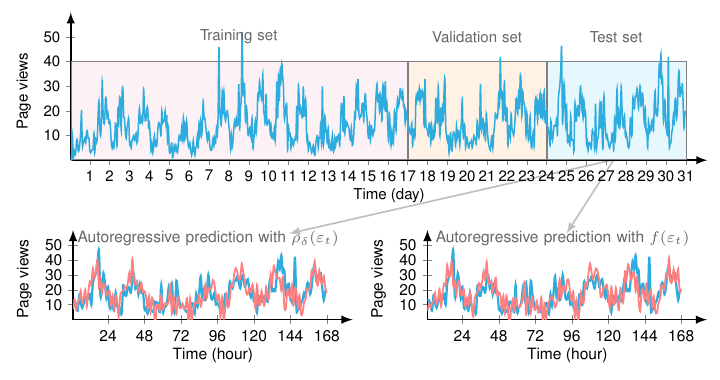}
\caption{Hourly page view time series of the Wikipedia article \texttt{Bayesian\_network} across January 2024.}
\label{bn_example}
\end{figure}

For the page view time series of \texttt{Bayesian\_network}\footnote{The Wikipedia page of \texttt{Bayesian\_network}: \url{https://en.wikipedia.org/wiki/Bayesian_network}.} in Figure~\ref{bn_example}, the optimal threshold tunes to $\delta=8$, which is substantially smaller than the case of \texttt{Machine\_learning}, suggesting a tighter ambient residual distribution where outliers are extreme relative to the baseline scale. Huber autoregression achieves $\operatorname{MAE}=6.12$ and $\operatorname{RMSE}=7.97$, compared to $\operatorname{MAE}=6.33$ and $\operatorname{RMSE}=8.24$ under $\ell_2$-norm autoregression. It demonstrates that Huber autoregression outperforms $\ell_2$-norm autoregression. Taken together, both case studies confirm that Huber autoregression consistently dominates $\ell_2$-norm autoregression across two time series with qualitatively different outlier regimes, in which the optimal $\delta$ is adapted to the noise scale of each time series.

To further verify this finding under controlled noise conditions, we add Student-$t$ noise at four degrees of freedom $\nu\in\{1,3,7,11\}$ to the training and validation sets, spanning a range from extremely heavy-tailed ($\nu=1$, Cauchy) to near-Gaussian ($\nu=11$). This allows us to isolate the effect of heavy tails on robust estimation. 

\begin{table*}[h!]
\caption{Prediction performance in MAE/RMSE on the test set for $\ell_2$-norm, Huber, robust loss, and Log-Huber autoregression under additive Student-$t$ noise with $\nu\in\{1,3,7,11\}$ degrees of freedom, evaluated on the Wikipedia page view time series.}
\label{student_t_noise_table}
\begin{center}
\begin{tabular}{l|cccc|cccc}
\toprule
\multirow{2}{*}{Model} & \multicolumn{4}{c|}{\texttt{Machine\_learning}} & \multicolumn{4}{c}{\texttt{Bayesian\_network}} \\
\cmidrule{2-5} \cmidrule{5-9}
& $\nu=1$ & $\nu=3$ & $\nu=7$ & $\nu=11$ & $\nu=1$ & $\nu=3$ & $\nu=7$ & $\nu=11$ \\
\midrule
$\ell_2$-norm & 71.42/94.05 & 64.72/81.82 & 64.64/81.75 & 64.81/82.00 & 19.48/24.05 & 6.39/8.28 & 6.36/8.28 & 6.35/8.30 \\
Huber & 55.87/71.38 & \textbf{58.60}/\textbf{73.93} & \textbf{58.34}/\textbf{73.67} & \textbf{58.33}/73.75 & 6.76/8.56 & 6.31/8.21 & 6.23/\textbf{8.10} & 6.24/8.13 \\
Robust loss ($p=2/3$) & \textbf{54.82}/\textbf{70.21} & 59.77/74.41 & 59.03/73.68 & 58.80/\textbf{73.35} & 7.23/9.07 & \textbf{6.30}/8.20 & \textbf{6.22}/8.12 & 6.18/8.07 \\
Robust loss ($p=1/2$) & 56.66/72.46 & 60.38/75.08 & 59.97/74.55 & 59.61/74.06 & \textbf{6.63}/\textbf{8.44} & \textbf{6.30}/\textbf{8.18} & 6.24/8.16 & \textbf{6.11}/\textbf{7.99} \\
Robust loss ($p=1/3$) & 56.69/72.34 & 60.96/75.81 & 60.29/74.93 & 60.20/74.94 & 7.14/9.01 & 6.34/8.21 & 6.26/8.16 & 6.20/8.11 \\
Log-Huber & 59.47/76.47 & 63.02/78.62 & 61.09/76.40 & 61.32/76.62 & 6.99/8.84 & 6.51/8.42 & 6.42/8.37 & 6.30/8.23 \\
\bottomrule
\end{tabular}
\end{center}
\end{table*}

Table~\ref{student_t_noise_table} reveals several pieces of evidence. The performance difference between robust autoregression and $\ell_2$-norm autoregression is most pronounced under $\nu=1$ noise: for the time series of \texttt{Machine\_learning}, the Huber autoregression significantly reduces both MAE (71.42 to 55.87) and RMSE (94.05 to 71.38) relative to the $\ell_2$-norm autoregression, with the other robust autoregression achieving comparable reductions. This result is consistent with the theoretical properties of the Cauchy distribution. As $\nu$ increases to 3, the performance difference is not as remarkable as $\nu=1$. For the time series of \texttt{Bayesian\_network} at $\nu=1$, the robust autoregression models remain stable and outperform the $\ell_2$-norm autoregression. 

Overall, a direct comparison of robust autoregression models shows that the estimators exhibit qualitatively similar performance across two time series. The experiments suggest that the distinction between linear and logarithmic tail growth is of limited practical consequence when outlier magnitudes are moderate relative to the signal scale. The Huber estimator uniformly dominates $\ell_2$-norm autoregression across all experimental conditions, with the magnitude of the performance gain increasing with heavy tails.

\subsection{High-Dimensional Time Series Prediction}

In what follows, we use two high-dimensional time series datasets: i) hourly Wikipedia page view time series consisting of 7,479 popular Wikipedia pages in January 2024 \cite{wikimedia_pageviews_dataset}; and ii) daily maximum temperature time series consisting of 6,289 stations in North America (5,380 stations in the US) from 2010 to 2021 \cite{thornton2022daymet}. For the Wikipedia data, we partition it into a 17-day training set, a 7-day validation set, and a 7-day test set. For the climate data, we use 2010--2019 as the training set, 2020 for validation, and 2021 as the test set. The prediction horizons of the Wikipedia data and the climate data are 12 hours and one day, respectively. The hyperparameter $\delta\in\mathbb{R}^{+}$ of the robust losses is tuned on the validation set from the candidate sets $\delta\in\{10,20,\ldots,100\}$ (Wikipedia) and $\delta\in\{1,2,\ldots,5\}$ (climate).

\begin{table*}[h!]
\caption{Prediction performance in MAE/RMSE on Wikipedia and climate time series datasets.}
\label{prediction_tab}
\begin{center}
\setlength{\tabcolsep}{5.5pt}
\begin{tabular}{l|c|cccccc}
\toprule
\multirow{2}{*}{Dataset} & \multirow{2}{*}{Model} & \multicolumn{6}{c}{Loss functions} \\
\cmidrule{3-8}
& & $\ell_2$-norm & Huber & Robust loss ($p=\frac{2}{3}$) & Robust loss ($p=\frac{1}{2}$) & Robust loss ($p=\frac{1}{3}$) & Log-Huber \\
\midrule
\multirow{7}{*}{Wikipedia} & AR & 2646/- & \textbf{1383}/- & 1989/- & 2103/- & 2219/- & 1792/- \\
& RR-VAR ($r=3$) & \textbf{264}/\textbf{1545} & 290/1553 & 303/1600 & 297/1655 & 315/1739 & 307/1672 \\
& RR-VAR ($r=4$) & \textbf{252}/1537 & 283/\underline{\textbf{1531}} & 289/1553 & 296/1620 & 284/1601 & 287/1552 \\
& CP-TAR ($r=3$) & \textbf{214}/\textbf{1582} & 301/1892 & 262/1759 & 263/1794 & 288/1762 & 281/1677 \\ 
& CP-TAR ($r=4$) & \textbf{1067}/\textbf{5755} & 1691/9289 & 1634/8825 & 1563/8421 & 1474/7890 & 1387/7331 \\
& TAR ($r=3$) & 232/1599 & \underline{\textbf{197}}/\textbf{1557} & 200/1559 & 208/1564 & 212/1578 & 219/1618 \\
& TAR ($r=4$) & 237/1630 & \textbf{208}/\textbf{1582} & 221/1619 & 226/1631 & 238/1638 & 240/1598 \\
\midrule
\multirow{7}{*}{Climate} 
& AR & \textbf{5.447}/\textbf{7.012} & 5.486/7.071 & 5.498/7.088 & 5.504/7.096 & 5.509/7.103 & 5.519/7.117 \\
& RR-VAR ($r=5$) & 2.953/3.872 & \textbf{2.828}/\textbf{3.725} & 2.840/3.752 & 2.846/3.764 & 2.855/3.781 & 2.870/3.811 \\
& RR-VAR ($r=6$) & 2.882/3.766 & \textbf{2.752}/\textbf{3.603} & 2.766/3.638 & 2.773/3.660 & 2.781/3.682 & 2.798/3.723 \\
& CP-TAR ($r=5$) & 3.059/3.984 & 3.343/4.321 & 3.229/4.188 & 3.281/4.268 & 3.345/4.366 & \textbf{2.963}/\textbf{3.912} \\
& CP-TAR ($r=6$) & 3.041/3.959 & 3.494/4.498 & 3.321/4.311 & 3.330/4.361 & 3.318/4.350 & \textbf{2.771}/\textbf{3.704} \\
& TAR ($r=5$) & 2.804/3.725 & 2.677/\textbf{3.579} & 2.691/3.615 & 2.682/3.615 & \textbf{2.676}/3.618 & 2.686/3.649 \\ 
& TAR ($r=6$) & 2.738/3.641 & 2.574/\underline{\textbf{3.459}} & \underline{\textbf{2.559}}/3.469 & 2.574/3.496 & 2.569/3.501 & 2.604/3.560 \\
\bottomrule
\end{tabular}
\end{center}
\end{table*}

For comparison, we consider autoregression (AR), reduced-rank vector autoregression (RR-VAR), and CP-based tensor autoregression (CP-TAR) as baselines. RR-VAR constrains the concatenated coefficient matrix to have rank at most $r$. CP-TAR is obtained from the Tucker model by fixing the core tensor $\mathcal{G}$ to the identity tensor (ones on the superdiagonal, which requires $R_w=R_u=R_v$), which yields a CP decomposition. The Tucker model with a free core is the proposed TAR, and TAR with robust losses is the proposed robust tensor autoregression. For all models, the rank is $r=R_w=R_u=R_v$; we use $r=3,4$ for the Wikipedia data and $r=5,6$ for the climate data. To isolate the effect of the loss, every model is fitted with six loss functions: $\ell_2$-norm, Huber, robust loss with $p\in\{2/3,1/2,1/3\}$, and log-Huber.

Table~\ref{prediction_tab} reports the test MAE/RMSE. On the Wikipedia data, the hyperparameter of AR is tuned as
$\delta=20$, while RR-VAR and TAR share $\delta=40$. On the climate data, the hyperparameter of AR
is tuned as $\delta=5$, while RR-VAR and TAR share $\delta=1$. The RMSEs of AR on the Wikipedia
data are omitted because they are much larger than those of the other models.
Within a row, the loss yielding the best value is read from the test results and is not selected on
the validation set. We do not report repeated runs, so differences of a few percent between loss
functions should be interpreted with caution. The following findings emerge.

\emph{The benefit of robust losses depends on the model.} For AR on the Wikipedia data, the
$\ell_2$-norm loss gives an MAE of 2646, and robust losses reduce it to 1383--2219, with the Huber
loss being best (48\% lower); even so, AR remains far worse than the low-rank models (MAE
197--315). On the climate data, robust losses do not help AR: MAE and RMSE increase monotonically as
$p$ decreases, but by at most about 1.5\% (5.447 to 5.519 and 7.012 to 7.117). For RR-VAR on the
Wikipedia data, the $\ell_2$-norm loss attains the best MAE for both ranks (264 and 252), whereas
robust losses increase it by 10--19\%; the best RMSE is attained by the $\ell_2$-norm loss for
$r=3$ (1545) and by the Huber loss for $r=4$ (1531, only 0.4\% below $\ell_2$-norm). On the climate
data, the Huber loss is best in both metrics for both ranks, reducing the MAE by 4--5\% and the RMSE
by about 4\% relative to the $\ell_2$-norm loss; performance deteriorates monotonically as $p$
decreases, although all robust losses remain better than the $\ell_2$-norm loss.

\emph{Robust TAR attains the lowest MAE on both datasets.} For TAR, the Huber loss alone reduces the MAE relative to the $\ell_2$-norm loss by 15\% ($r=3$: 232$\to$197) and 12\% ($r=4$: 237$\to$208) on Wikipedia, and by 5\% ($r=5$: 2.804$\to$2.677) and 6\% ($r=6$: 2.738$\to$2.574) on the climate data; the RMSE decreases by 3--5\% in the same comparisons. Across model classes, the best robust TAR reaches an MAE of 197 on the Wikipedia data versus 1383 for AR, 214 for CP-TAR, and 252 for RR-VAR, and 2.559 on the climate data versus 5.447,
2.771, and 2.752. In RMSE, robust TAR is also best on the climate data (3.459 versus 3.603 for RR-VAR, 3.704 for CP-TAR, and 7.012 for AR). On the Wikipedia data, however, RR-VAR with the Huber loss ($r=4$) has a 1.7\% lower RMSE (1531) than the best TAR (1557). Hence on that dataset the advantage of TAR lies in the average error (MAE) rather than in the RMSE, which is more sensitive to large errors.

\emph{The full Tucker core is mostly, but not always, better than a CP core.} TAR outperforms CP-TAR in 23 of the 24 combinations of dataset, rank, and loss, in both metrics; the exception is the $\ell_2$-norm loss on Wikipedia with $r=3$, where CP-TAR is slightly better (214/1582 versus 232/1599). CP-TAR is also unstable: on Wikipedia, its MAE increases from 214 for $r=3$ to 1067 for $r=4$ under the $\ell_2$-norm loss, and robust losses are worse than the $\ell_2$-norm loss in 18 of 20 cases in both metrics. The exceptions are the log-Huber loss on the climate data (MAE 3.059 to 2.963 for $r=5$ and 3.041 to 2.771 for $r=6$). Since CP-TAR is not separately tuned and appears unstable at $r=4$ on Wikipedia, we draw no conclusion about robust losses for CP-TAR.

\emph{Huber is a strong default; smaller $p$ brings no consistent additional benefit.} For TAR, the Huber loss is best in RMSE in all four settings and in MAE on Wikipedia (197 and 208). On the climate data, the best MAE is obtained at $p=1/3$ ($r=5$) and $p=2/3$ ($r=6$), but it improves on the Huber loss by at most 0.6\%. The RMSE increases as $p$ decreases in three of the four TAR settings (the exception is log-Huber for $r=4$ on Wikipedia), e.g., from 3.459 to 3.560 between Huber and log-Huber for $r=6$ on the climate data. On Wikipedia with $r=4$, the heavier-tailed losses ($p\le1/3$ and log-Huber) are no better than the $\ell_2$-norm loss in MAE (238--240 versus 237), whereas the Huber loss reduces it by 12\%. In short, for AR, RR-VAR, and TAR we find no setting in which a nonconvex member of the family gives a material gain over the Huber loss.

\begin{figure*}[h!]
\centering
\includegraphics[width=0.85\textwidth]{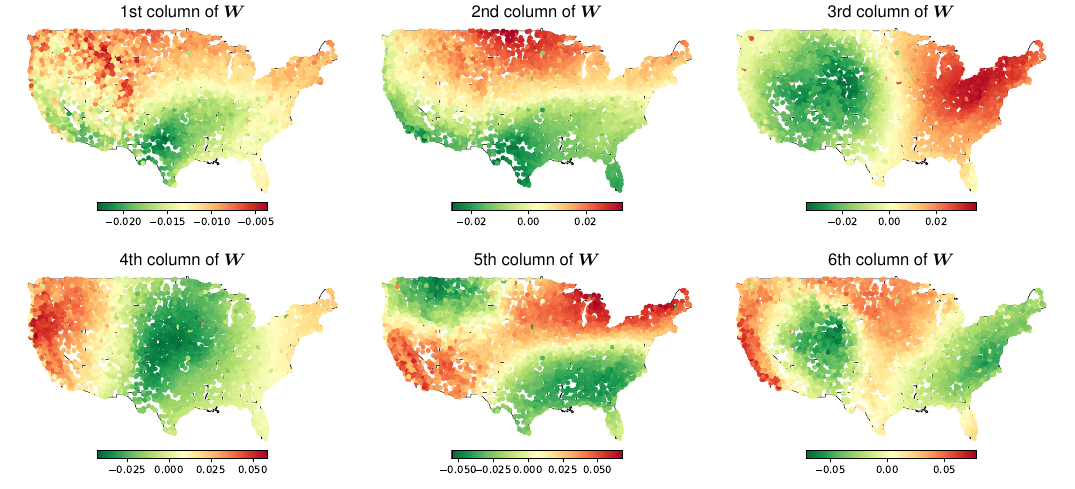}
\caption{Spatial patterns in the factor matrix $\boldsymbol{W}$ of daily temperature data in the contiguous US.}
\label{us_temp_pattern}
\end{figure*}

Beyond prediction accuracy, the factor matrix $\boldsymbol{W}_{\text{sub}}\in\mathbb{R}^{5380\times 6}$ (i.e., 5,380 stations in the US) estimated by robust TAR with the robust loss shows spatially coherent patterns (Figure~\ref{us_temp_pattern}). The 1st, 2nd, and 5th columns display north--south (latitudinal) gradients, while the 3rd, 4th, and 6th columns separate regional clusters such as the interior Great Plains, coastal zones, and mountain ranges. Since the Tucker factors are only identified up to invertible transformations, we regard these patterns as suggestive of geographic structure rather than as unique components.

\section{Conclusion}\label{conclusion}

We introduced a robust tensor autoregression framework that combines a low-rank Tucker decomposition
of the coefficient tensor with a family of smoothed robust losses interpolating between the
Huber loss ($p=1$) and the log-Huber loss ($p=0$). We established gradient bounds for the
loss family, characterized the residual densities it implies, and solved the resulting
nonconvex problem by alternating minimization with IRLS block updates, each evaluated by
warm-started CG with an Einstein-summation scheme that avoids forming Kronecker products.
Under bounded iterates and a uniform curvature condition, every block update decreases the
objective and every limit point is a stationary point; we do not claim convergence of the
whole sequence or global optimality.

Experiments on Wikipedia page views and North American temperatures show that robust losses
substantially reduce the error of Tucker TAR relative to the $\ell_2$-norm loss, and that robust
TAR attains the lowest MAE among the compared models. The gains in RMSE are smaller and not
uniform: on the Wikipedia data, Huber-based RR-VAR has a slightly lower RMSE than robust
TAR. Within the robust family, the Huber loss is a strong default, and smaller $p$ offers at
most modest additional gains in some settings. Limitations include the unverifiable
assumptions of the convergence analysis and the lack of repeated runs. Future work includes
time-varying tensor factorizations, adaptive selection of $p$ and $\delta$, and online
updates for streaming data.

\ifCLASSOPTIONcompsoc
  \section*{Acknowledgments}
\else
  \section*{Acknowledgment}
\fi

This research is based upon work supported by the Mens, Manus, and Machina (M3S), which is an interdisciplinary research group (IRG) of the Singapore MIT Alliance for Research and Technology (SMART) center.

\ifCLASSOPTIONcaptionsoff
  \newpage
\fi



%

\bibliographystyle{IEEEtran}
\bibliography{references}

%


\begin{IEEEbiography}[{\includegraphics[width=1in,height=1.25in,clip,keepaspectratio]{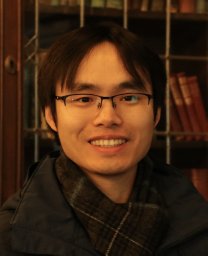}}]{Xinyu Chen} is an Assistant Professor at the University of Central Florida (UCF), Orlando, USA. Prior to joining UCF, he was a Postdoctoral Associate at Massachusetts Institute of Technology, Cambridge, USA. He received his Ph.D. degree from the University of Montreal, Montreal, Canada. His current research centers on machine learning, optimization, spatiotemporal data modeling, intelligent transportation systems, and urban science. \end{IEEEbiography}

\begin{IEEEbiography}[{\includegraphics[width=1in,height=1.25in,clip,keepaspectratio]{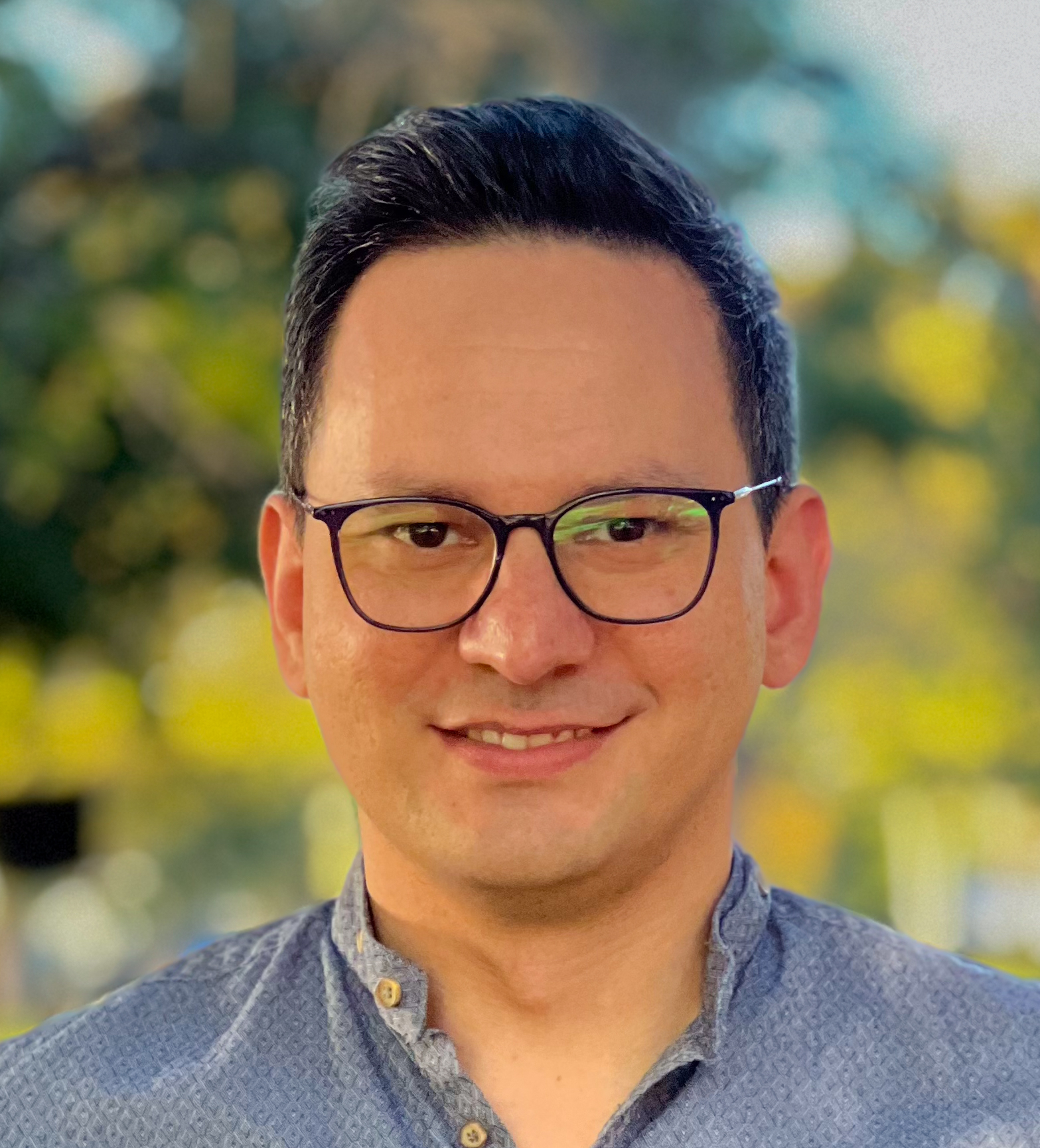}}]{Christian Kümmerle} is an Assistant Professor at the University of Central Florida (UCF), Orlando, USA. Prior to joining UCF, he was an Assistant Professor at the University of North Carolina at Charlotte and a Postdoctoral Fellow at Johns Hopkins University. He received his Ph.D. degree in Mathematics from the Technical University of Munich, Germany. His current research centers on the mathematical foundations of machine learning, nonconvex optimization, and efficient algorithms for large-scale data.
\end{IEEEbiography}

\begin{IEEEbiography}[{\includegraphics[width=1in,height=1.25in,clip,keepaspectratio]{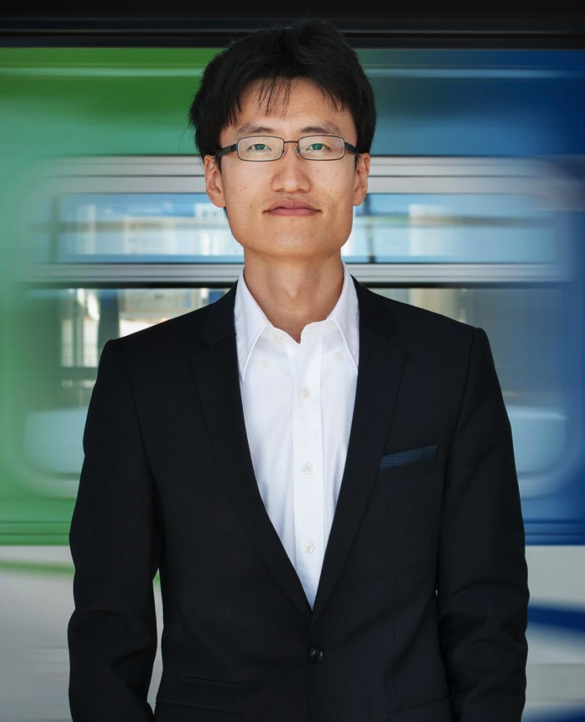}}]{Jinhua Zhao}
is currently the Class 1941 Professor of City and Transportation and head of Department of Urban Studies and Planning at MIT. He brings behavioral science and transportation technology together to shape travel behavior, design mobility systems, and reform urban policies. He directs the MIT Urban Mobility Laboratory and Public Transit Laboratory.
\end{IEEEbiography}


\vfill


\end{document}